\documentclass{article}
\usepackage{iclr2027_conference,times}

\usepackage{amsmath,amsfonts,bm}

\def\eqref#1{equation~\ref{#1}}

\def\1{\bm{1}}

\DeclareMathAlphabet{\mathsfit}{\encodingdefault}{\sfdefault}{m}{sl}
\SetMathAlphabet{\mathsfit}{bold}{\encodingdefault}{\sfdefault}{bx}{n}

\usepackage{hyperref}
\usepackage{url}
\usepackage{booktabs}
\usepackage{longtable}
\usepackage{multirow}
\usepackage{graphicx}
\usepackage{caption}
\usepackage{pifont}
\usepackage{fontawesome5}
\usepackage{float}
\usepackage{enumitem}
\usepackage{xspace}

\usepackage[table]{xcolor}
\definecolor{bestc}{HTML}{C9E0F7}
\definecolor{secondc}{HTML}{E6F1FC}
\definecolor{cmarkc}{HTML}{2E7D32}
\definecolor{xmarkc}{HTML}{C62828}
\definecolor{projectlink}{HTML}{367DBD}

\newcommand{\bs}[1]{\cellcolor{bestc}\textbf{#1}}
\newcommand{\sd}[1]{\cellcolor{secondc}#1}
\newcommand{\legend}[2]{{\setlength{\fboxsep}{1pt}\colorbox{#1}{\vphantom{Xg}#2}}}

\title{CoLM: Controllable Generation for\\
Text-Driven Humanoid Loco-Manipulation
}

\author{Han Jiang$^{*}$ \quad Siheng Zhao$^{*\ddagger}$ \quad Ting-Hsuan Chen \quad Yue Wang$^{\dagger}$ \\[3pt]
{\normalfont USC Physical Superintelligence (PSI) Lab} \\[2pt]
{\normalfont\small $^{*}$Equal contribution \quad $^{\dagger}$Corresponding author \quad $^{\ddagger}$Project lead}}

\newcommand{\cmark}{\textcolor{cmarkc}{\ding{51}}}
\newcommand{\xmark}{\textcolor{xmarkc}{\ding{55}}}
\newcommand{\methodname}{CoLM\xspace}

\iclrfinalcopy
\hypersetup{
    pdftitle={CoLM: Controllable Generation for Text-Driven Humanoid Loco-Manipulation},
    pdfauthor={Han Jiang, Siheng Zhao, Ting-Hsuan Chen, Yue Wang}
}
\begin{document}

\maketitle

\vspace{-2.5em}
\begin{flushleft}
\hspace*{\tabcolsep}{\normalfont\hypersetup{hidelinks}\href{https://colm-humanoid.github.io/}{\textcolor{projectlink}{\faGlobe\ Project Page}}\qquad
\href{https://github.com/CoLM-Humanoid/CoLM}{\textcolor{projectlink}{\faGithub\ Code}}}
\end{flushleft}
\vspace{-0.2em}
\begin{figure}[h]
\centering
\includegraphics[width=\textwidth]{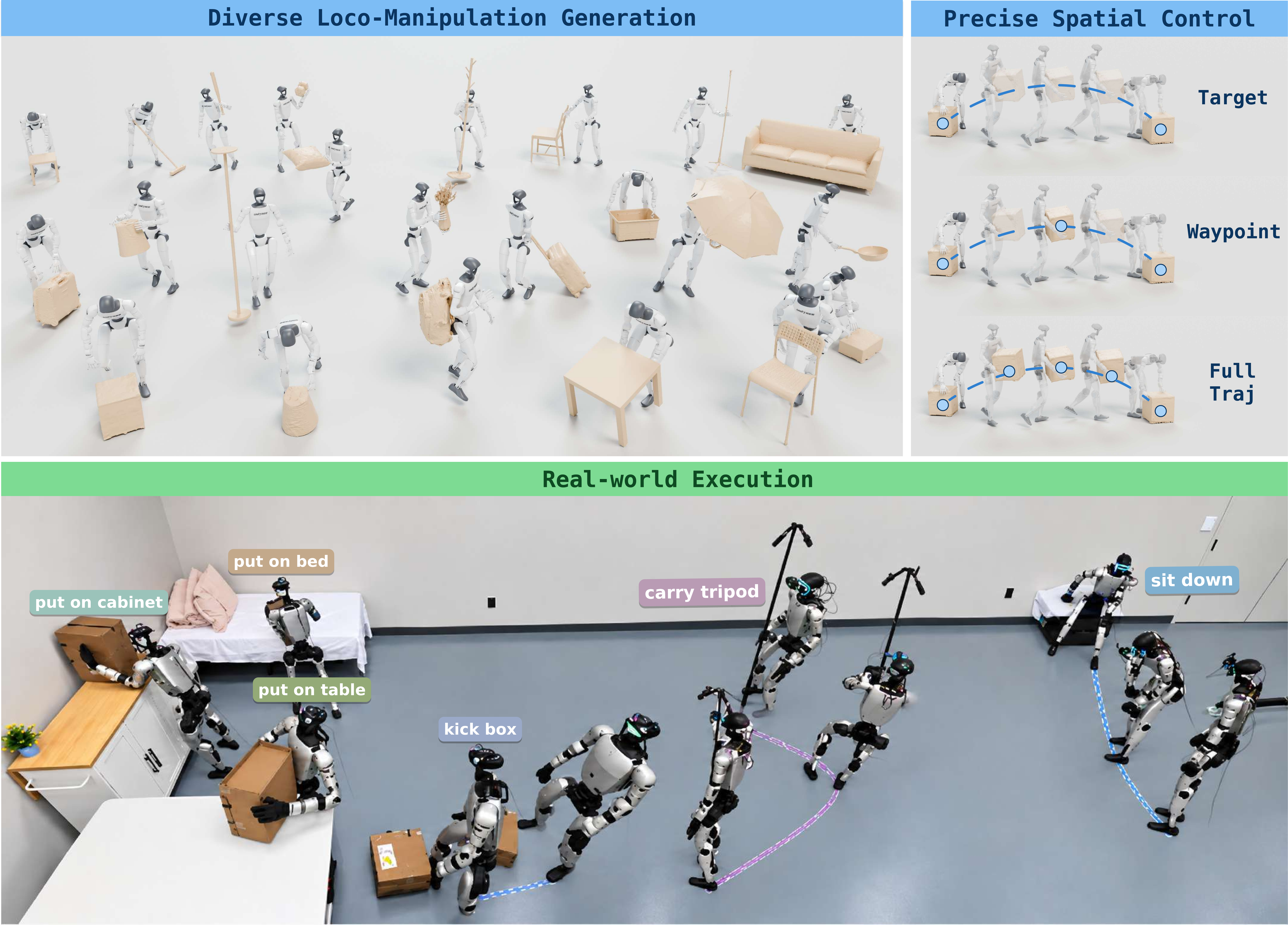}
\captionsetup{width=\textwidth}
\caption{CoLM generates diverse loco-manipulation motions conditioned on text and spatial constraints and demonstrates its applicability to real-world tasks.}
\label{fig:teaser}
\end{figure}

\vspace{8pt}
\begingroup
\setlength{\leftmargini}{0pt}
\begin{abstract}
Humanoid loco-manipulation requires coordinated whole-body motion that is semantically aligned, contact-consistent, spatially controllable, and physically executable. However, collecting such motion data through teleoperation or motion capture is costly, while existing generative approaches do not model or control the manipulated object.
To this end, we present \textbf{\methodname}, a framework for generating and executing humanoid loco-manipulation from language and explicit object-level spatial constraints. 
Given a text description, object geometry, and the initial humanoid and object states, \methodname jointly generates humanoid and object motion while supporting spatial control ranging from a target object pose to a full trajectory. 
To provide training data at scale, we construct a humanoid loco-manipulation dataset by retargeting existing human-object interaction data to humanoid with \textit{contact-guided refinement}.
We further introduce the \textit{interaction field}, a dense representation of humanoid-object spatial relations that serves as a shared interaction objective across generation and execution.
Experiments show that \methodname outperforms existing baselines in motion quality, semantic fidelity, contact preservation, and dynamic executability, while satisfying specified object-level spatial constraints without sacrificing contact quality.
We further demonstrate the real-world applicability of \methodname through successful execution of diverse loco-manipulation tasks on a Unitree G1 humanoid. 
Additional results are available on our \href{https://colm-humanoid.github.io/}{website}.
\end{abstract}

\endgroup
\vspace{-0.5em}
\section{introduction}
Humanoid loco-manipulation is more than generating plausible whole-body motion. A humanoid must coordinate locomotion and contact to move an object to a desired pose or along a prescribed path. 
This calls for controllability at both the semantic and geometric levels: language specifies what interaction to perform, while object-level spatial constraints specify where the object should go and how it should move. Additionally, the humanoid must preserve the robot--object contacts required by the interaction throughout the motion.
However, obtaining such motion remains a major bottleneck.
Teleoperation~\citep{omnih2o, homie, twist2} and motion capture~\citep{omomo, behave} provide high-quality references but are difficult to scale due to the need for specialized setups and manual operation. Generative model, however, offers a scalable alternative by synthesizing diverse humanoid loco-manipulation motion from user-specified conditions.

Despite recent advances in humanoid motion generation, most existing approaches~\citep{kimodo, uh-1, textop, from-w1} generate diverse body-only motions from text but do not model or control the manipulated object. Prior human--object interaction methods~\citep{hoi-diff, cg-hoi, interdiff} bring objects into the generation process, but adapting their outputs to humanoid robots introduces a substantial embodiment gap. Consequently, generating humanoid loco-manipulation that follows both task descriptions and specified object motion while preserving physical interaction remains challenging.

We present \textbf{\methodname}, a framework for generating and executing humanoid loco-manipulation from language and object-level spatial constraints (Fig.~\ref{fig:teaser}). Given a text description, object geometry, and the initial states of the humanoid and object, \methodname jointly generates humanoid and object motion. In addition to language, it supports spatial control from an object target pose to a complete trajectory, enforced as hard spatial constraint. A goal-conditioned RL policy then tracks the generated motion for physical execution.
To provide training data at scale, we retarget six public human--object interaction datasets to humanoid robot and introduce \textit{contact-guided refinement} to recover contacts lost during body-only retargeting, producing around 10k humanoid loco-manipulation trajectories.
To preserve interaction geometry during both generation and execution, we introduce an \textit{interaction field}, a dense representation of robot--object spatial relations. During generation, the field is jointly predicted with motion and used to enforce geometric consistency. During execution, it defines a dense tracking reward that encourages the robot to preserve the reference interaction geometry.
Experiments show that \methodname generates humanoid loco-manipulation motions with more accurate object contact than existing baselines, satisfies specified object spatial constraints while maintaining contact, and improves physical execution through interaction-aware tracking. We further demonstrate the successful deployment of \methodname on a real Unitree G1 robot.

In summary, our contributions are threefold:
\begin{itemize}[leftmargin=*,itemsep=0pt,parsep=0pt,topsep=0pt,partopsep=0pt]
\item We introduce \methodname, a unified framework for language-conditioned humanoid loco-manipulation generation with explicit object-level spatial control and physical robot execution.
\item To support scalable learning of contact-rich interactions, we build a 10K-scale humanoid loco-manipulation dataset using a retargeting pipeline with explicit contact-guided refinement.
\item We introduce interaction field, which explicitly models humanoid-object spatial relations and improves both motion generation and tracking when used as a shared interaction objective.
\end{itemize}

\vspace{-0.5em}
\section{related works}
\vspace{-1em}
\begin{figure}[h]
\centering
\begin{minipage}[b]{0.48\linewidth}
    \vspace{0pt}
    \centering
    \setlength{\tabcolsep}{4pt}
\resizebox{\linewidth}{!}{\begin{tabular}{lccccc}
\toprule
Method & Emb. & Object & Text & \shortstack{Object Control} & Constraint \\
\midrule
CHOIS~\citeyearpar{chois} & Human & \cmark & \cmark & \cmark & Soft \\
DreamControl~\citeyearpar{dreamcontrol} & Human & \xmark & \cmark & \xmark & \xmark \\
Kimodo~\citeyearpar{kimodo} & Robot & \xmark & \cmark & \xmark & \xmark \\
OMG~\citeyearpar{omg} & Robot & \xmark & \cmark & \xmark & \xmark \\
GRAIL~\citeyearpar{grail} & Robot & \cmark & \cmark & \xmark & \xmark \\
VLK~\citeyearpar{vlk} & Robot & \cmark & \cmark & \xmark & \xmark \\
\midrule
\textbf{\methodname} & \textbf{Robot} & \cmark & \cmark & \cmark & \textbf{Hard} \\
\bottomrule
\end{tabular}}

    \captionof{table}{Comparison of representative methods.}
    \label{tab:comparison}
\end{minipage}
\hfill
\begin{minipage}[b]{0.51\linewidth}
    \vspace{0pt}
    \centering
    \includegraphics[width=\linewidth]{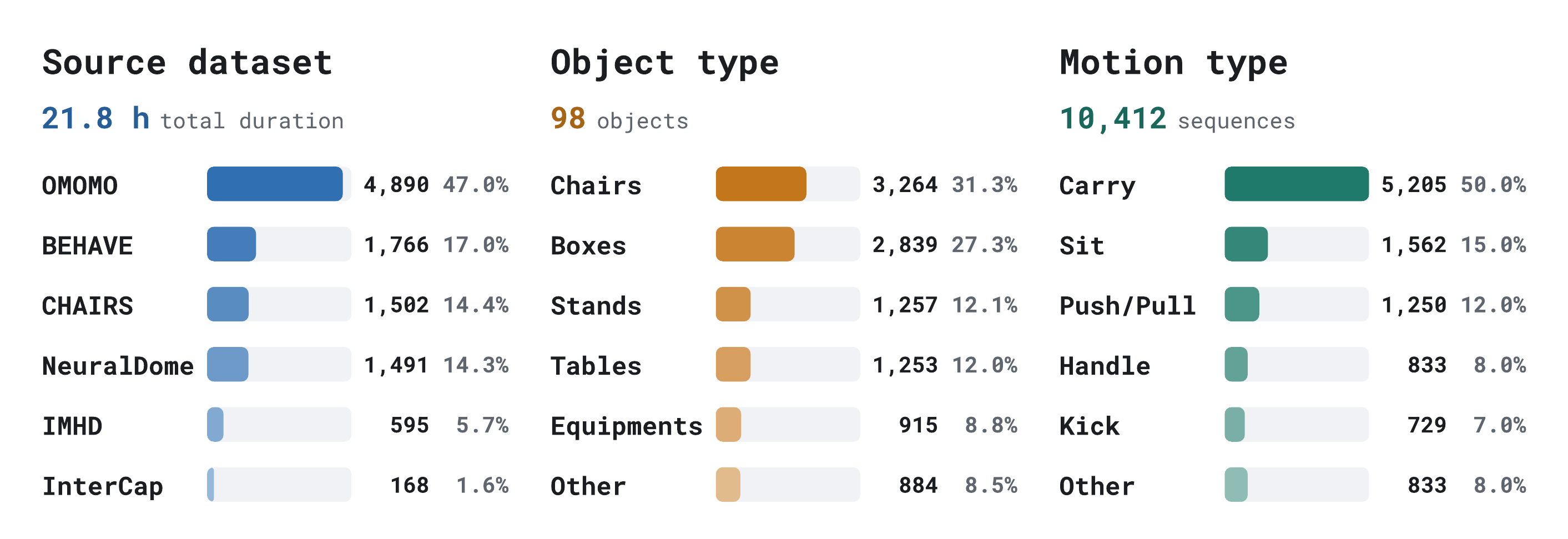}
    \captionof{figure}{Distribution of our curated dataset.}
    \label{fig:dataset_distribution}
\end{minipage}
\end{figure}
\vspace{-1em}

\paragraph{Humanoid Loco-Manipulation}
Early humanoid loco-manipulation methods address individual tasks through reward engineering ~\citep{opt2skill, sim2realbox}, or use specialized architectures such as skill blending and hierarchical task policies~\citep{skillblender, falcon}. 
More recent approaches formulate loco-manipulation as a motion-tracking problem, training policies to jointly follow reference humanoid and object trajectories and thereby reducing the need for task-specific reward design~\citep{hdmi, resmimic, grail, ladderman}.
This paradigm, however, relies on suitable reference motions, which are typically acquired through teleoperation~\citep{omnih2o, twist2}, motion capture~\citep{omomo, behave}, or video reconstruction~\citep{hdmi, grail} and remain costly and difficult to obtain at scale. In contrast, \methodname directly generates humanoid loco-manipulation data from text and explicit object-level spatial constraints, providing a scalable data source for physical execution.

\vspace{-1em}

\paragraph{Motion and Interaction Generation.}
Text-to-motion models~\citep{mdm, mld, motiondiffuse} synthesize human motion from language but typically omit objects and their interactions. Human-object interaction generation methods, such as CHOIS~\citep{chois}, jointly model human and object motion but are designed for human embodiments. Recent works extend generation to humanoids: DreamControl~\citep{dreamcontrol} controls human joints before retargeting the generated motion to humanoid robot, whereas Kimodo~\citep{kimodo} directly generates motion on the robot embodiment. However, these methods impose spatial control on body motion without explicitly modeling or controlling the manipulated object. In contrast, \methodname jointly generates humanoid and object motion under explicit object-level spatial constraints (Table~\ref{tab:comparison}), supporting control through target poses, intermediate waypoints, and full trajectories.

\vspace{-0.5em}
\section{Method}

\begin{figure}[!t]
\centering
\includegraphics[width=\textwidth]{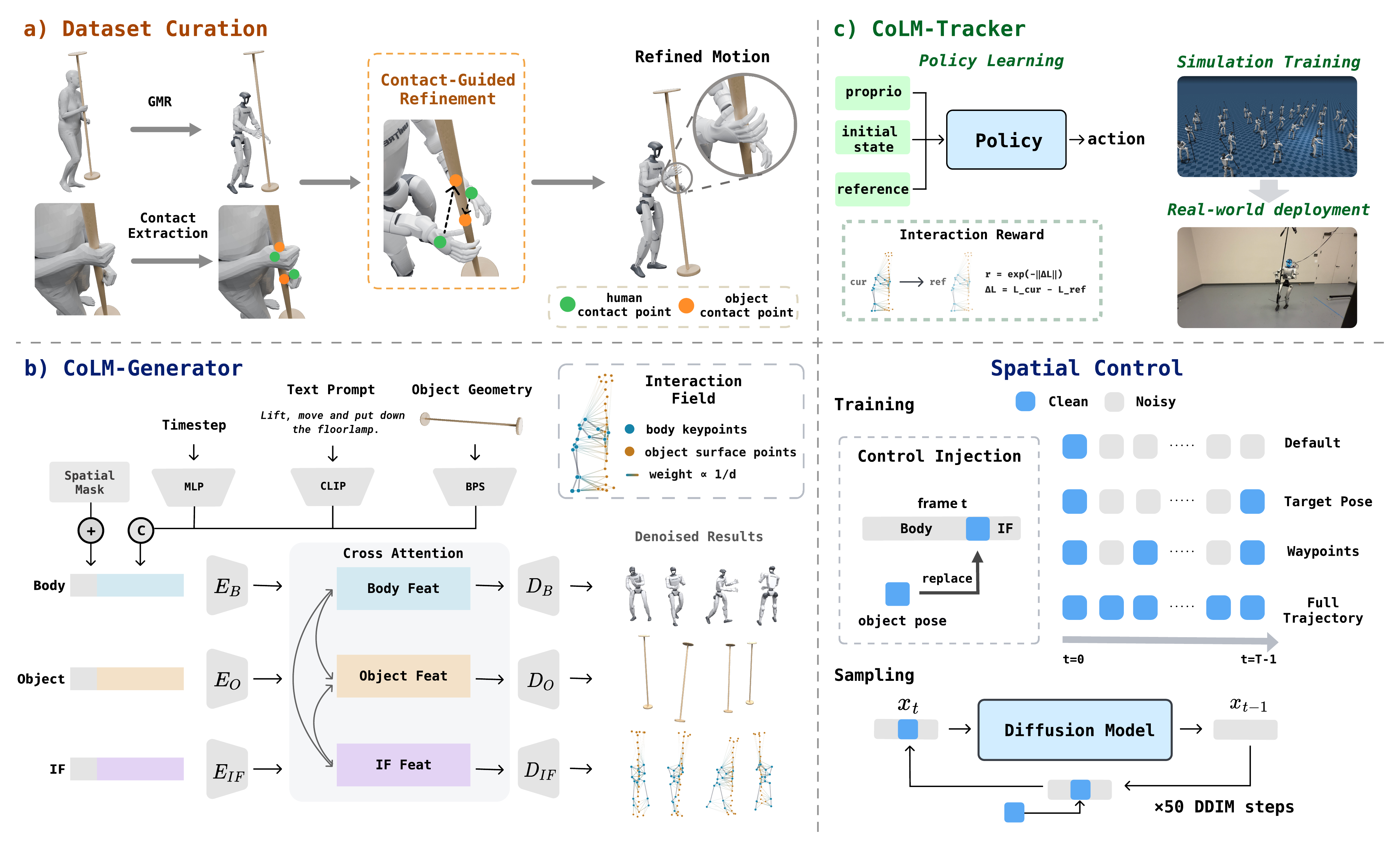}
\caption{Overview of \methodname, including humanoid loco-manipulation dataset curation, interaction-aware controllable motion generation, and whole-body tracking.}
\label{fig:pipeline}
\end{figure}

\vspace{-0.5em}
\subsection{Dataset curation}\label{sec:dataset_curation}
\vspace{-0.5em}
Our dataset is constructed from six public human–object interaction datasets~\citep{omomo, behave, chairs, neuraldome, imhd, intercap}. Each clip consists of paired human and object motion trajectories $\{(\mathbf{h}_t, \mathbf{m}_t)\}_{t=1}^T$, together with the corresponding object mesh $\mathcal{M}$. To convert these clips into humanoid loco-manipulation trajectories $\{(\mathbf{r}_t, \mathbf{o}_t)\}_{t=1}^T$, we first retarget the human motion $\mathbf{h}_t$ to an initial robot motion $\mathbf{b}_t$~\citep{gmr}, as shown in Fig.~\ref{fig:pipeline}. Since body-only retargeting does not accurately preserve physical contacts, we subsequently apply \textbf{contact-guided refinement} using contacts extracted from the source data. Specifically, we first adjust the object motion $\mathbf{m}_t$ to align with the original contact locations, yielding $\mathbf{o}_t$. 
We then refine $\mathbf{b}_t$ to recover these contacts while preserving motion fidelity. The optimization further encourages temporal smoothness and stable foot placement while enforcing joint-limit and nonpenetration constraints, ultimately producing $\mathbf{r}_t$.
Fig.~\ref{fig:dataset_distribution} shows the dataset distribution across source datasets, object types, and motion types. More details are provided in Appendix~\ref{sec:app-retarget}.

\vspace{-0.5em}
\subsection{CoLM-Generator}\label{sec:colm_generator}
Using the curated trajectories, \methodname-Generator jointly models robot motion, object motion, and their interaction geometry. Conditioned on a text prompt and object geometry, it generates humanoid loco-manipulation trajectories while optionally satisfying user-specified spatial constraints.
\subsubsection{Motion Representation}
At each sequence timestep $t$, we represent the motion as
$\mathbf{x}_t =[\mathbf{r}_t \mid \mathbf{o}_t \mid \mathbf{L}_t]$.
Here, $\mathbf{r}_t$ encodes the robot motion, including the root pose, joint poses, joint velocities, and binary foot-contact. $\mathbf{o}_t$ encodes the object pose and velocity and $\mathbf{L}_t$ encodes the interaction field.

\vspace{-1em}

\paragraph{Interaction Field.}
Although interaction geometry is implicit in the motion trajectories, we encode it explicitly as a dense interaction field $\mathbf{L}_t$ to provide direct supervision for their spatial coupling, and facilitate the learning of coordinated robot--object motion.
Let $\mathbf{p}_t\in\mathbb{R}^{K\times3}$ denote robot body keypoints in the object-centric frame, and let $\mathbf{q}\in \mathbb{R}^{M\times3}$ denote farthest-point samples of the object mesh $\mathcal{M}$.
We stack $\mathbf{p}_t$ and $\mathbf{q}$ as $\mathbf{V}_t\in \mathbb{R}^{(K+M)\times 3}$, whose $i$-th row is $\mathbf{v}_{t,i}$, and treat the $K$+$M$ points as nodes of a fully connected graph and assign normalized inverse-distance weights:
\vspace{-0.2em}
\begin{equation}
  d_{t,ij}=\lVert\mathbf{v}_{t,i}-\mathbf{v}_{t,j}\rVert_2,
  \qquad
W_{t,ij}
=
\frac{d_{t,ij}^{-1}}
     {\sum_{\ell\neq i} d_{t,i\ell}^{-1}}
\quad \text{for } i\neq j,
\qquad
W_{t,ii}=0.
\end{equation}
\vspace{-1.5em}

The interaction field is then defined as:
\begin{equation}
\label{eq:field}
\mathbf{L}_t
=
(\mathbf{I}-\mathbf{W}_t)\mathbf{V}_t
=
\mathbf{V}_t-\mathbf{W}_t\mathbf{V}_t
\in\mathbb{R}^{(K+M)\times3}.
\end{equation}
\vspace{-1.5em}

Each row of $\mathbf{L}_t$ represents the offset of a robot keypoint or object surface point from its surrounding spatial configuration. The inverse-distance weighting emphasizes nearby geometry, causing robot--object relations to change smoothly as the robot approaches and contacts the object. This provides a dense interaction signal beyond binary contact states. We then flatten $\mathbf{L}_t$ into a feature vector.

\subsubsection{Model Architecture}
\paragraph{Multi-Stream Transformer.}
\methodname-Generator adopts a multi-stream Transformer~\citep{transformer} with separate streams for robot motion $\mathbf{r}_t$, object motion $\mathbf{o}_t$, and interaction field $\mathbf{L}_t$.
We prepend three conditioning tokens to each stream: the diffusion step, object geometry, and text prompt. The object geometry is encoded using a Basis Point Set representation~\citep{bps}, while the text prompt is encoded using CLIP~\citep{clip}.
Each stream first processes its modality independently. A three-way cross-attention module then enables information exchange among the robot, object, and interaction streams. By explicitly encoding the relative geometry between the robot and object, the interaction stream provides interaction-aware features that guide the two motion streams toward geometrically consistent robot-object interactions.

\vspace{-1em}

\paragraph{Training Objective.}
We train \methodname-Generator with the $\mathbf{x}_0$-prediction formulation of DDPM~\citep{ddpm}. We first apply a component-wise reconstruction loss $\mathcal{L}_{\mathrm{rec}}$ to supervise the predicted robot motion, object motion, and interaction field.
However, component-wise reconstruction alone doesn't ensure consistent interaction geometry. We thus apply forward kinematics to the predicted robot motion, recompute the interaction field from the predicted robot and object motions, and align its body-keypoint features with the ground truth:

\vspace{-1.5em}
\begin{equation}
\mathcal{L}_{\mathrm{cons}}
=
\sum_{t=1}^{T}
\sum_{k=1}^{K}
w_{t,k}
\left\|
\mathbf{L}^{\mathrm{fk}}_{t,k}(\hat{\mathbf{x}}_0)
-
\mathbf{L}^{\mathrm{gt}}_{t,k}
\right\|_2^2,
\qquad
w_{t,k}
=
\frac{
\exp\left(-d_{t,k}^{\mathrm{gt}}/\tau\right)
}{
\sum_{j=1}^{K}
\exp\left(-d_{t,j}^{\mathrm{gt}}/\tau\right)
}.
\end{equation}
\vspace{-0.5em}

Here, $\mathbf{L}^{\mathrm{fk}}_{t,k}$ and $\mathbf{L}^{\mathrm{gt}}_{t,k}$ denote the recomputed and ground-truth interaction field for body keypoint $k$ at timestep $t$. $w_{t,k}$ is a softmax over the distance $d_{t,k}^{\mathrm{gt}}$ from keypoint $k$ to its nearest object-surface sample, so the loss concentrates on keypoints near contact. The final objective is
$
\mathcal{L}
=
\mathcal{L}_{\mathrm{rec}}
+
\mathcal{L}_{\mathrm{cons}}.
$

\subsubsection{Spatial Control}
Beyond text-conditioned generation, practical tasks may specify how the object should move. 
\methodname-Generator supports three forms of spatial control: a full object trajectory, a target object pose, and a set of intermediate waypoints. We unify them through masked conditioning. 
The full-trajectory mode conditions the object pose at every frame, whereas the target and waypoint modes condition it only at the specified frames.
During training, entries of the noisy sequence $\mathbf{x}_t$ selected by a binary mask $\mathbf{m}$ are replaced with their clean values from $\mathbf{x}_0$. In all modes, the complete first frame is conditioned to specify the initial state. The model then predicts the remaining robot motion, object motion, and interaction field.
At inference time, we reimpose the constraints before each network evaluation and after each denoising update:
\begin{equation}
\mathbf{x}_t
\leftarrow
\mathbf{m}\odot\mathbf{x}^{\mathrm{cond}}
+
(1-\mathbf{m})\odot\mathbf{x}_t,
\end{equation}
where $\mathbf{x}^{\mathrm{cond}}$ contains the clean first-frame features and specified object poses. For the target and waypoint modes, we additionally apply endpoint gradient guidance to shape the approach toward the final pose. Hard conditioning ensures that the generated kinematic reference exactly satisfies the specified poses, while guidance shapes the motion between them. More details are in Appendix~\ref{sec:app-generator_guidance}.

\subsection{CoLM-Tracker}\label{sec:colm_tracker}

While \methodname-Generator produces reference data, physical execution requires a policy that tracks them under robot and object dynamics. We therefore train an interaction-aware whole-body tracking policy with an asymmetric actor-critic architecture optimized using PPO~\citep{ppo}. Standard robot and object tracking rewards supervise the two trajectories separately but do not explicitly preserve their relative geometry. We address this with an additional interaction reward.

\vspace{-1em}
\paragraph{Interaction Reward.}
We define the interaction reward using the same interaction field employed by \methodname-Generator (Eq.~\ref{eq:field}). At each timestep $t$, we compute $\mathbf{L}_t^{\mathrm{cur}}$ from the simulated state and $\mathbf{L}_t^{\mathrm{ref}}$ from the reference trajectory:
\vspace{-1em}
\begin{equation}
r_t^{\mathrm{IF}}
=
\exp\left(
-\frac{1}{\sigma}
\sum_{i=1}^{K+M}
\alpha_i
\left\|
\mathbf{L}_{t,i}^{\mathrm{cur}}
-
\mathbf{L}_{t,i}^{\mathrm{ref}}
\right\|_2
\right),
\end{equation}
where $\alpha_i$ applies the same distance-based softmax weighting as in $\mathcal{L}_{\mathrm{cons}}$, computed from the reference keypoint-to-anchor distances, and $\sigma$ controls the reward sensitivity. This reward encourages the tracker to preserve the reference robot--object geometry throughout execution. Additional policy and training details are provided in Appendix~\ref{sec:app-tracker_detail}.

\vspace{-0.5em}
\section{experiments}
\vspace{-0.5em}
We evaluate \methodname from data construction to physical execution. We first assess motion quality in the retargeted dataset (Sec.~\ref{sec:exp-retarget}), then evaluate the generator's semantic fidelity and executability (Sec.~\ref{sec:exp-generator_main}) and its ability to satisfy object-level spatial constraints (Sec.~\ref{sec:exp-generator_control}). We further evaluate loco-manipulation tracking in simulation (Sec.~\ref{sec:exp-tracker}) and demonstrate the complete framework on a real humanoid (Sec.~\ref{sec:exp-realworld}). Finally, ablations examine the contributions of interaction-field prediction, geometric consistency, and the interaction reward (Sec.~\ref{sec:exp-ablation}).
\vspace{-0.5em}

\subsection{Retargeting Quality Evaluation}
\vspace{-0.5em}
\label{sec:exp-retarget}
\begin{figure}[h]
    \centering
    \begin{minipage}[b]{0.51\linewidth}
        \vspace{0pt}
        \centering
        \setlength{\tabcolsep}{6pt}
\resizebox{\linewidth}{!}{\begin{tabular}{lccc}
\toprule
Method & Jitter ($10^2$\,m/s$^3$) $\downarrow$ & Contact F1 (\%) $\uparrow$ & Gap (cm) $\downarrow$ \\
\midrule
OmniRetarget & 2.45 & 43.1 & 6.60 \\
GMR & 0.85 & 28.8 & 10.26 \\
\textbf{Ours} & \textbf{0.47} & \textbf{82.5} & \textbf{4.42} \\
\bottomrule
\end{tabular}}

        \captionof{table}{\textbf{Quantitative results} of retargeting. Best results are in \textbf{bold}. Our method best preserves source contacts, with the highest Contact F1, smallest contact gap, and lowest jitter.}
        \label{tab:retargeting_comparison}
    \end{minipage}
    \hfill
    \begin{minipage}[b]{0.44\linewidth}
        \vspace{0pt}
        \centering
        \includegraphics[width=\linewidth]{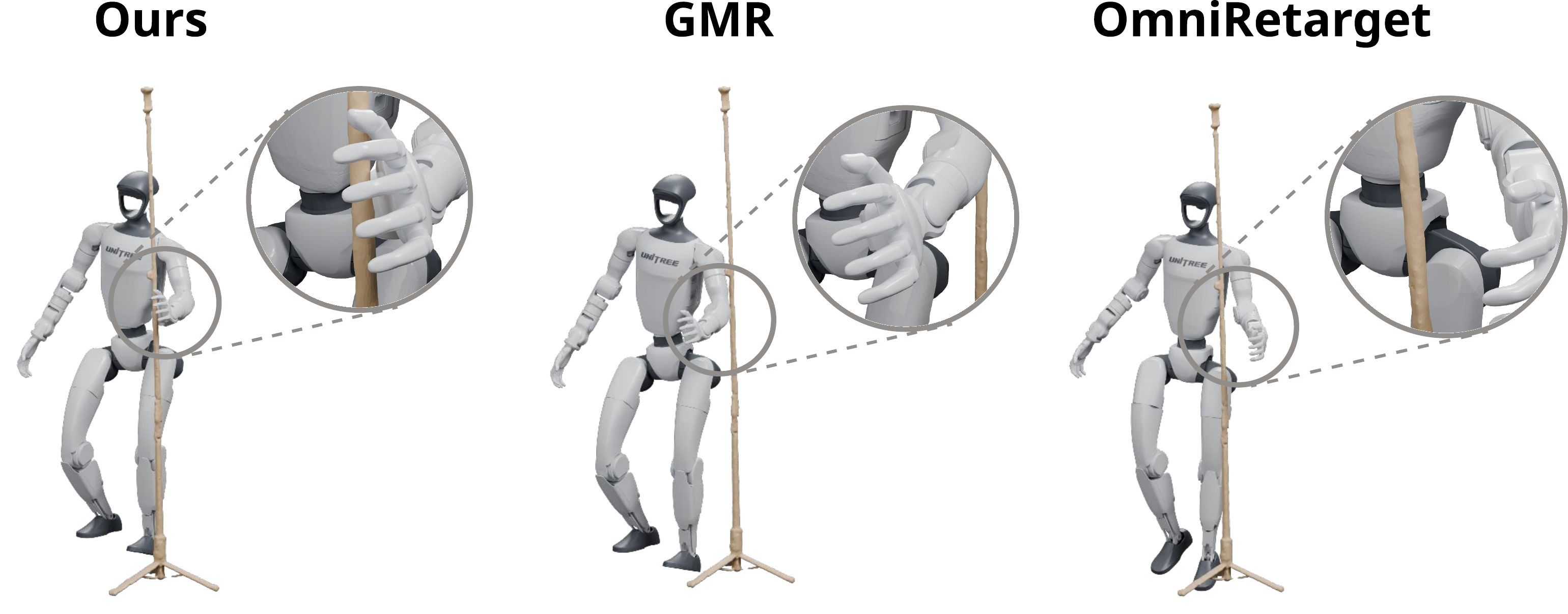}
        \captionof{figure}{\textbf{Qualitative results} of retargeting. Our method preserves accurate contact.}
        \label{fig:retarget_qualitative}
    \end{minipage}
    \end{figure}

We evaluate whether contact-guided refinement recovers source contacts while preserving motion smoothness. All methods are compared on the $9{,}130$ clips for which OmniRetarget returns feasible solutions (Appendix~\ref{sec:app-eval_retarget}).

\vspace{-1em}

\paragraph{Baselines.}
We compare our method against existing methods. GMR~\citep{gmr} is a general retargeting method that optimizes body motion without explicitly modeling the object. OmniRetarget~\citep{omniretarget} explicitly preserves human-object spatial relations during retargeting.

\vspace{-1em}

\paragraph{Metrics.}
\label{sec:retarget-metric_definition}
Jitter measures the third-order smoothness of joint positions. Contact F1 compares binary contact labels for each frame and body region, using human-object proximity for source labels and robot-link--object proximity for retargeted labels. We report the harmonic mean of precision and recall. Gap measures link-to-object surface distance where source contacts are lost.

\vspace{-1em}

\paragraph{Results.}
Table~\ref{tab:retargeting_comparison} shows that contact-guided refinement recovers accurate contact while improving motion smoothness. Contact F1 reaches $82.5\%$, exceeding the interaction-aware OmniRetarget by $39.4$ percentage points and GMR by $53.7$ points. The contact gap decreases to $4.42$\,cm from $6.60$\,cm and $10.26$\,cm, respectively, while jitter is lowest at $0.47$. These gains provide more faithful contact references for downstream training without sacrificing motion smoothness. Fig.~\ref{fig:retarget_qualitative} illustrates that while GMR and OmniRetarget lose contact, our method preserves it.

\subsection{CoLM-Generator Evaluation}

\subsubsection{Text-Conditioned Generation}
\label{sec:exp-generator_main}
We evaluate on $597$ of the $600$ test sequences after filtering short clips, covering diverse object and motion categories. All methods share the train/test split (Appendix~\ref{sec:app-eval_generation}).

\vspace{-1em}

\paragraph{Baselines.}
DreamControl~\citep{dreamcontrol} generates human motion under joint-level control before retargeting to G1; Kimodo~\citep{kimodo} directly generates robot motion with end-effector control. For both methods, we extract end-effector poses from ground-truth motions as control conditions and pair the generated body motions with ground-truth object trajectories for evaluation. CHOIS~\citep{chois} jointly generates human and object motion from object waypoints. CHOIS + Retarget applies our contact-guided retargeting pipeline to the generated human motion; CHOIS (G1) directly generates robot and object motion on the same embodiment as our model. Ours (Human) + Retarget uses our generator on a human skeleton before retargeting, testing the embodiment gap against direct robot-space generation.

\vspace{-1em}

\paragraph{Metrics.}
\label{sec:exp-generator_metric}
We evaluate all the methods from three aspects. Details are provided in Appendix~\ref{sec:app-eval_setup}. 
\vspace{-0.5em}

\emph{Semantic fidelity.}
We evaluate whether the generated motion matches the text description and follows the distribution of real motions. We use a TMR~\citep{tmr} evaluator trained on our training split and report FID between generated and reference motion embeddings, R@3 for text-motion retrieval, MM-Dist between motion and text embeddings, and Diversity.
\vspace{-0.5em}

\emph{Kinematic quality.}
We evaluate whether the generated motion preserves meaningful humanoid-object interaction geometry. We report Contact F1, Foot Skate, and Jitter. Contact F1 compares generated contacts with robot reference contacts; Jitter measures third-order positional variation. Foot Skate measures foot speed over frames labelled as foot contact, quantifying unintended sliding.

\vspace{-0.5em}

\emph{Dynamic executability.}
We evaluate whether generated motions can be executed in a physical environment. Joint Limit measures the fraction of joint-angle samples outside the URDF limits, while Tracking SR measures whether a physics-based tracker successfully follows each generated sequence. Tracking SR uses the same $100$ clips and success criterion as Sec.~\ref{sec:exp-tracker}.

\begin{figure}[t]
    \centering
    \includegraphics[width=\textwidth]{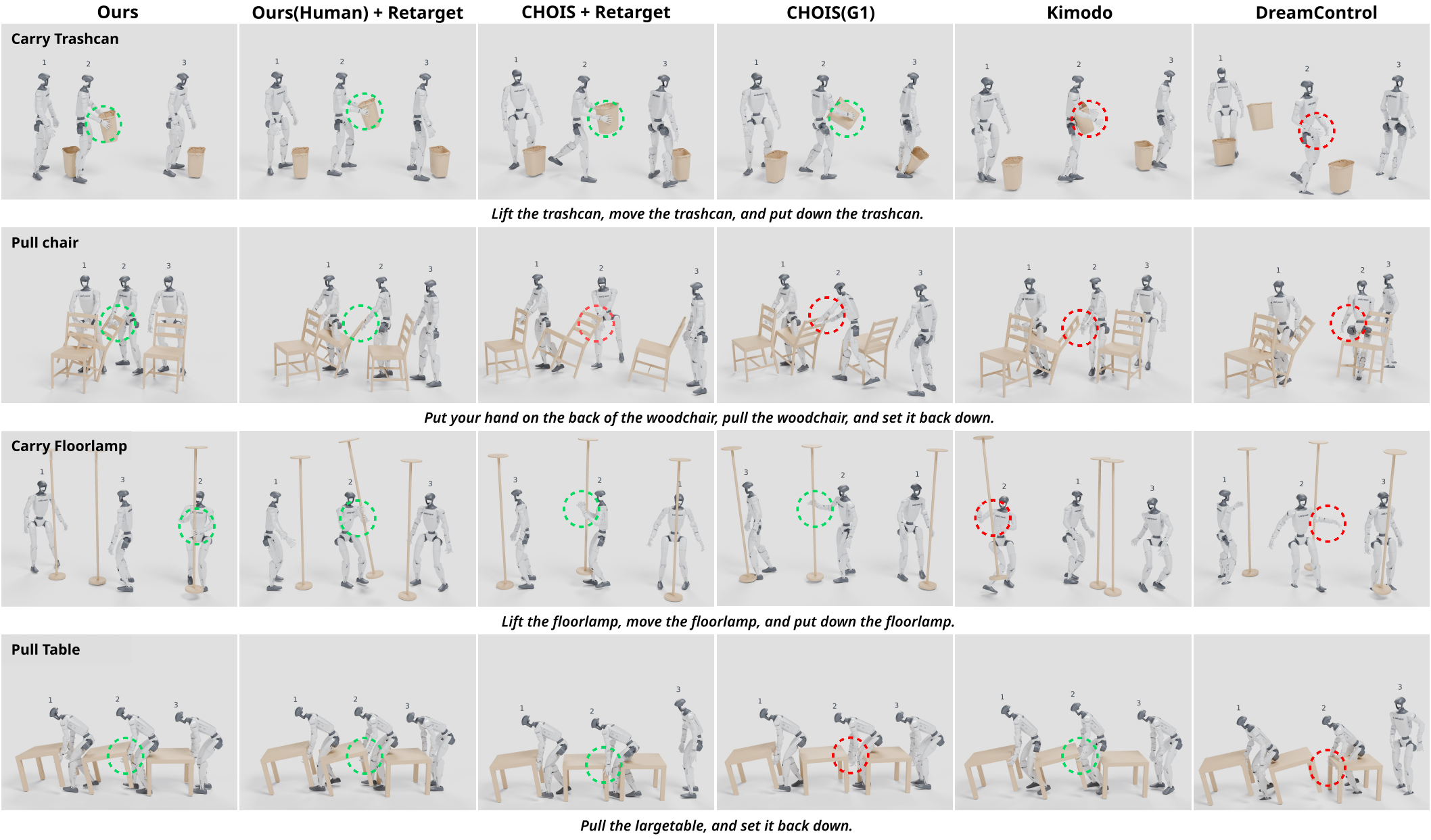}
    \caption{\textbf{Qualitative results} of CoLM-Generator and other methods. Green dashed circles denote correct contacts, while red dashed circles denote lost contacts or wrong contacts.}
    \label{fig:generator_qualitative}
\end{figure}

\vspace{-1em}
\paragraph{Results.}
CoLM-Generator improves semantic fidelity, contact preservation, and executability together (Table~\ref{tab:generator_main}). Compared with CHOIS (G1) on the same embodiment, it reduces FID by $43\%$ ($3.14$ to $1.80$) and improves Contact F1 and Tracking SR by $21.9$ and $30.6$ percentage points, reaching $71.2\%$ and $89.9\%$. It also achieves the best R@3 and MM-Dist among generated methods, with near-ground-truth diversity ($1.39$ vs.\ $1.40$). Direct robot-space generation improves Contact F1 by $2.5$ points and SR by $5.6$ points over Ours (Human) + Retarget, bringing it within $1.5$ points of ground truth. Foot skating remains low, although retargeting-based methods achieve fewer joint-limit violations. The higher SR despite this trade-off suggests that kinematic validity alone does not determine interaction executability. Compared with Kimodo, Contact F1 and SR improve by $15.3$ and $21.4$ points despite its ground-truth end-effector conditions. This gap highlights the value of jointly modeling body-object interaction beyond specifying body-level control signals.
Fig.~\ref{fig:generator_qualitative} illustrates improved contact preservation. In \emph{Pull Chair}, CHOIS + Retarget, CHOIS (G1), and Kimodo lose hand contact; in \emph{Carry Trashcan}, Kimodo places the object against the torso instead of maintaining hand contact. DreamControl totally fails to preserve interaction across all the tasks. Our method maintains the intended hand-object contacts in these examples.

\begin{table*}[t]
\centering
\caption{\textbf{Quantitative results and ablations of loco-manipulation generation}. IF denotes the Interaction Field generation branch and $\mathcal{L}_{\mathrm{cons}}$ the geometric consistency loss. FID is multiplied by 100 for readability. Foot Skate is in cm/s and Jitter is in $10^2$\,m/s$^3$. Contact F1, Joint Limit and Tracking SR are in \%. \legend{bestc}{Best} and \legend{secondc}{second best} results are highlighted.}
\label{tab:generator_main}
\resizebox{\linewidth}{!}{
\begin{tabular}{lcccc|ccc|cc}
\toprule
\multirow{2}{*}{\textbf{Method}}
& \multicolumn{4}{c|}{\textbf{Semantic Fidelity}}
& \multicolumn{3}{c|}{\textbf{Kinematic Quality}}
& \multicolumn{2}{c}{\textbf{Dynamic Executability}} \\
\cmidrule(lr){2-5}
\cmidrule(lr){6-8}
\cmidrule(lr){9-10}
& FID $\downarrow$
& R@3 $\uparrow$
& MM-Dist $\downarrow$
& Diversity $\rightarrow$
& Contact F1 $\uparrow$
& Foot Skate $\downarrow$
& Jitter $\downarrow$
& Joint Limit $\downarrow$
& Tracking SR $\uparrow$ \\
\midrule
Ground Truth
& 0.10 & 0.709 & 0.690 & 1.40
& 100.0 & 3.45 & 0.45
& 0.70 & 91.4 \\
\midrule
DreamControl
& 4.89 & 0.545 & 0.760 & 1.27
& 28.5 & 8.98 & 1.58
& 1.69 & 35.8 \\
Kimodo
& 3.79 & 0.661 & 0.756 & 1.33
& 55.9 & 5.81 & 0.43
& 2.59 & 68.5 \\
CHOIS + Retarget
& 3.56 & 0.583 & 0.775 & 1.34
& 51.2 & 7.52 & \sd{0.29}
& \bs{0.28} & 64.3 \\
CHOIS (G1)
& 3.14 & 0.659 & 0.734 & 1.37
& 49.3 & 8.21 & 0.57
& 0.95 & 59.3 \\
\midrule
Ours (Human) + Retarget
& 2.83 & 0.667 & \sd{0.703} & 1.37
& \sd{68.7} & \bs{4.13} & \bs{0.17}
& \sd{0.33} & \sd{84.3} \\
Ours w/o IF
& 2.92 & 0.676 & 0.715 & \sd{1.38}
& 63.2 & 4.42 & 0.40
& 0.84 & 75.3 \\
Ours w/o $\mathcal{L}_{\mathrm{cons}}$
& \sd{2.76} & \sd{0.680} & 0.705 & 1.36
& 62.0 & \sd{4.31} & 0.39
& 0.81 & 76.4 \\
Ours w/o IF \& $\mathcal{L}_{\mathrm{cons}}$
& 3.24 & 0.665 & 0.726 & 1.37
& 56.0 & 4.49 & 0.42
& 0.91 & 71.1 \\
\textbf{Ours}
& \bs{1.80} & \bs{0.687} & \bs{0.697} & \bs{1.39}
& \bs{71.2} & 4.34 & 0.41
& 0.82 & \bs{89.9} \\
\bottomrule
\end{tabular}
}
\end{table*}

\vspace{-0.5em}

\begin{figure}[t]
    \centering
    \includegraphics[width=\textwidth]{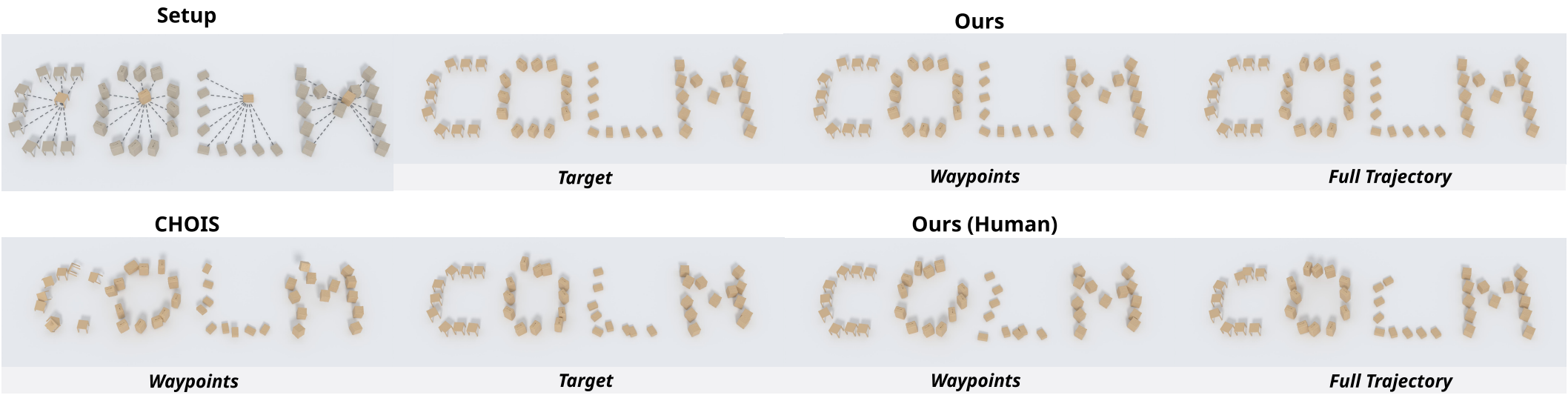}
    \caption{\textbf{Qualitative results} of spatial control ability. The setup illustrates the initial object positions and the target pattern formed by moving the objects to desired locations. Our method accurately fulfills these spatial constraints, forming exactly the target pattern in all three control modes.}
    \label{fig:generator_control}
\end{figure}

\begin{table*}[t]
\centering
\caption{\textbf{Quantitative results of motion generation with spatial control}.
$T^{\text{end}}_{\text{obj}}$ and $T_{\text{obj}}$ are in cm, $O^{\text{end}}_{\text{obj}}$ and $O_{\text{obj}}$ are in degrees. \legend{bestc}{Best} and \legend{secondc}{second best} results are highlighted.}
\label{tab:generator_control}
\resizebox{\linewidth}{!}{
\begin{tabular}{llcccc|ccc}
\toprule
\multirow{2}{*}{\textbf{Method}}
& \multirow{2}{*}{\textbf{Mode}}
& \multicolumn{4}{c|}{\textbf{Control Accuracy}}
& \multicolumn{3}{c}{\textbf{Kinematic Quality}} \\
\cmidrule(lr){3-6}
\cmidrule(lr){7-9}
&
& $T^{\text{end}}_{\text{obj}}$ $\downarrow$
& $O^{\text{end}}_{\text{obj}}$ $\downarrow$
& $T_{\text{obj}}$ $\downarrow$
& $O_{\text{obj}}$ $\downarrow$
& Contact F1 $\uparrow$
& Foot Skate $\downarrow$
& Jitter $\downarrow$ \\
\midrule

Ground Truth
& --
& 0
& 0
& 0
& 0
& 100.0
& 3.45
& 0.45 \\

\midrule

CHOIS + Retarget
& waypoints
& 17.37
& 46.70
& 20.80
& 41.23
& 51.2
& 7.52
& 0.29 \\

CHOIS (G1)
& waypoints
& \sd{8.12}
& 12.15
& 19.45
& 21.57
& 46.3
& 9.93
& 0.56 \\

\midrule

\multirow{3}{*}{Ours (Human) + Retarget}

& target
& 20.90
& 1.59
& 28.88
& 35.49
& 67.5
& \bs{3.29}
& \bs{0.19} \\

& waypoints
& 20.70
& 1.59
& 25.34
& 28.83
& 69.1
& \sd{3.32}
& \sd{0.20} \\

& full trajectory
& 13.23
& \sd{1.56}
& \sd{11.02}
& \sd{1.56}
& 68.8
& 3.43
& \sd{0.20} \\

\midrule

\multirow{3}{*}{\textbf{Ours}}

& target
& \bs{0.00}
& \bs{0.00}
& 24.07
& 32.00
& \bs{72.3}
& 4.21
& 0.45 \\

& waypoints
& \bs{0.00}
& \bs{0.00}
& 19.39
& 24.98
& 70.1
& 4.28
& 0.41 \\

& full trajectory
& \bs{0.00}
& \bs{0.00}
& \bs{0.00}
& \bs{0.00}
& \sd{71.8}
& 4.41
& 0.48 \\

\bottomrule
\end{tabular}
}
\end{table*}

\subsubsection{Spatial Control}
\label{sec:exp-generator_control}
We evaluate whether CoLM-Generator can satisfy spatial constraints while preserving interaction.

\vspace{-1em}

\paragraph{Baselines.}
Since DreamControl~\citep{dreamcontrol} and Kimodo~\citep{kimodo} do not support object-level spatial control, we include CHOIS + Retarget, CHOIS (G1), and the human-skeleton variant of our method. Ours (Human) + Retarget tests the effect of imposing spatial constraints before retargeting, while CHOIS (G1) compares object-level control on the same robot embodiment without subsequent retargeting.

\vspace{-1em}

\paragraph{Metrics.}
\emph{Control accuracy} is measured by translation and orientation errors. We report both final-frame errors, $T^{\mathrm{end}}_{\mathrm{obj}}$ and $O^{\mathrm{end}}_{\mathrm{obj}}$, and sequence-level errors, $T_{\mathrm{obj}}$ and $O_{\mathrm{obj}}$, averaged over all frames. Translation error is measured by Euclidean distance, while orientation error is measured by geodesic rotation distance.
\emph{Interaction quality} is evaluated using Contact F1, Foot Skate, and Jitter, following the same definitions as in Sec.~\ref{sec:exp-generator_main}.

\vspace{-1em}

\paragraph{Results.}

CoLM-Generator satisfies hard object-level spatial constraints while maintaining contact (Fig.~\ref{fig:generator_control} and Table~\ref{tab:generator_control}). Contact F1 remains at $70.1$--$72.3\%$ across control modes, close to the default $71.2\%$ and above all compared methods. Conditioned poses are fixed during denoising, giving zero final-pose errors in all modes and zero sequence-level errors under full-trajectory control; these guarantees apply to generated references. In contrast, the human-skeleton variant incurs $13.23$\,cm final translation error after retargeting even with full-trajectory control. Direct robot-space generation also improves Contact F1 over this variant by $4.8$, $1.0$, and $3.0$ points under target, waypoint, and full-trajectory control, respectively, combining accurate spatial control with better interaction quality.
Adding waypoints reduces our sequence-level translation and orientation errors from $24.07$\,cm and $32.00^\circ$ to $19.39$\,cm and $24.98^\circ$. CHOIS (G1) has similar sequence-level errors but misses the endpoint by $8.12$\,cm and $12.15^\circ$, with $46.3\%$ Contact F1.

\vspace{-0.5em}
\subsection{CoLM-Tracker Evaluation}
\label{sec:exp-tracker}
\begin{figure}[t]
    \centering
    \includegraphics[width=\textwidth]{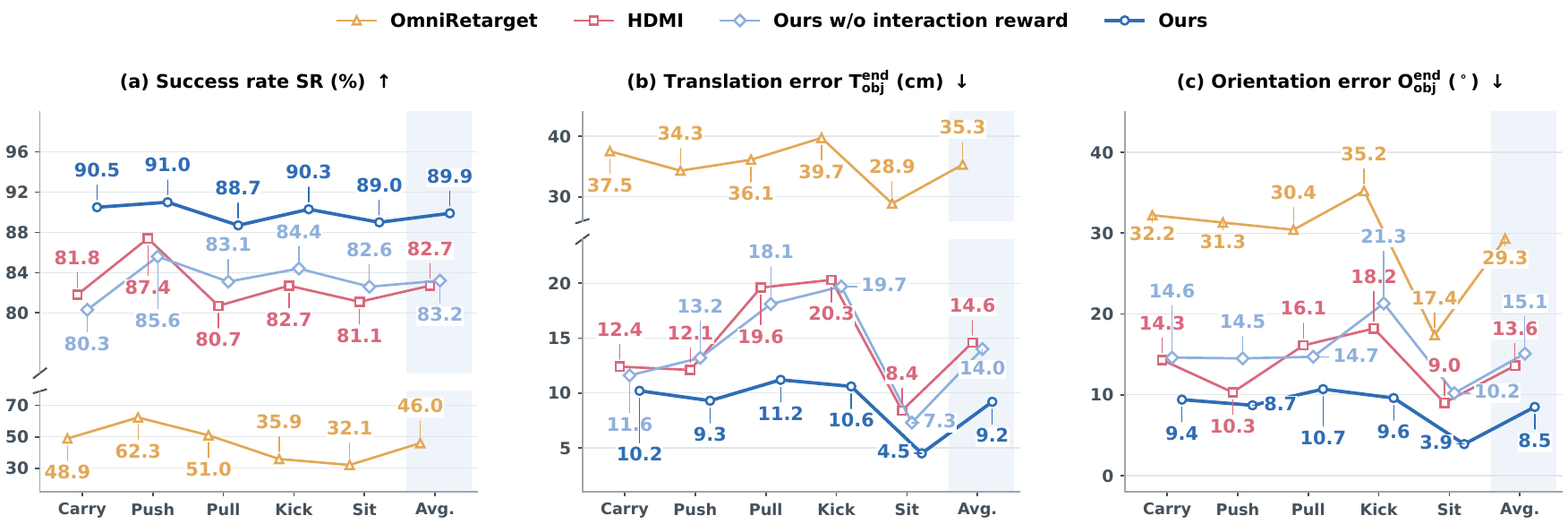}
    \caption{\textbf{Tracker comparison and interaction reward ablation.} Results are evaluated on the same $100$ generated reference clips across five interaction categories with $1024$ environments.}
    \label{fig:tracker_results}
\end{figure}
We evaluate $100$ CoLM-Generator references from the test set: $20$ each for carry, push, pull, kick, and sit. They cover $48$ objects from all six datasets and two-hand, one-hand, foot, and pelvis contacts. Each tracker trains one policy per clip; we report category-wise and overall averages.

\vspace{-1em}

\paragraph{Baselines.}
We compare with HDMI~\citep{hdmi} and OmniRetarget~\citep{omniretarget}. OmniRetarget follows reference body and object trajectories through standard motion tracking rewards. HDMI jointly introduces a reward to encourage contacts.

\vspace{-1em}

\paragraph{Metrics.}
We report success rate (SR) and final object pose errors. SR is the percentage of rollouts completed without termination and with mean object position error at most $20$\,cm. Final translation and orientation errors, $T^{\mathrm{end}}_{\mathrm{obj}}$ and $O^{\mathrm{end}}_{\mathrm{obj}}$, compare the rollout-end object pose with the intended final pose (Appendix~\ref{sec:app-eval_setup}).

\vspace{-1em}

\paragraph{Results.}
CoLM-Tracker improves both execution success and final object error (Fig.~\ref{fig:tracker_results}), leading on all metrics across all categories. Overall SR reaches $89.9\%$, exceeding HDMI and OmniRetarget by $7.2$ and $43.9$ points, with gains of $3.6$--$8.7$ points over HDMI across categories. Average final translation and orientation errors decrease to $9.2$\,cm and $8.5^\circ$, from HDMI's $14.6$\,cm and $13.6^\circ$ and OmniRetarget's $35.3$\,cm and $29.3^\circ$, reducing both errors by about $37\%$ relative to HDMI.

\subsection{Real-World Deployment}
\label{sec:exp-realworld}
\begin{figure}[t]
    \centering
    \begin{minipage}[c]{0.26\linewidth}
        \centering
        \includegraphics[width=\linewidth]{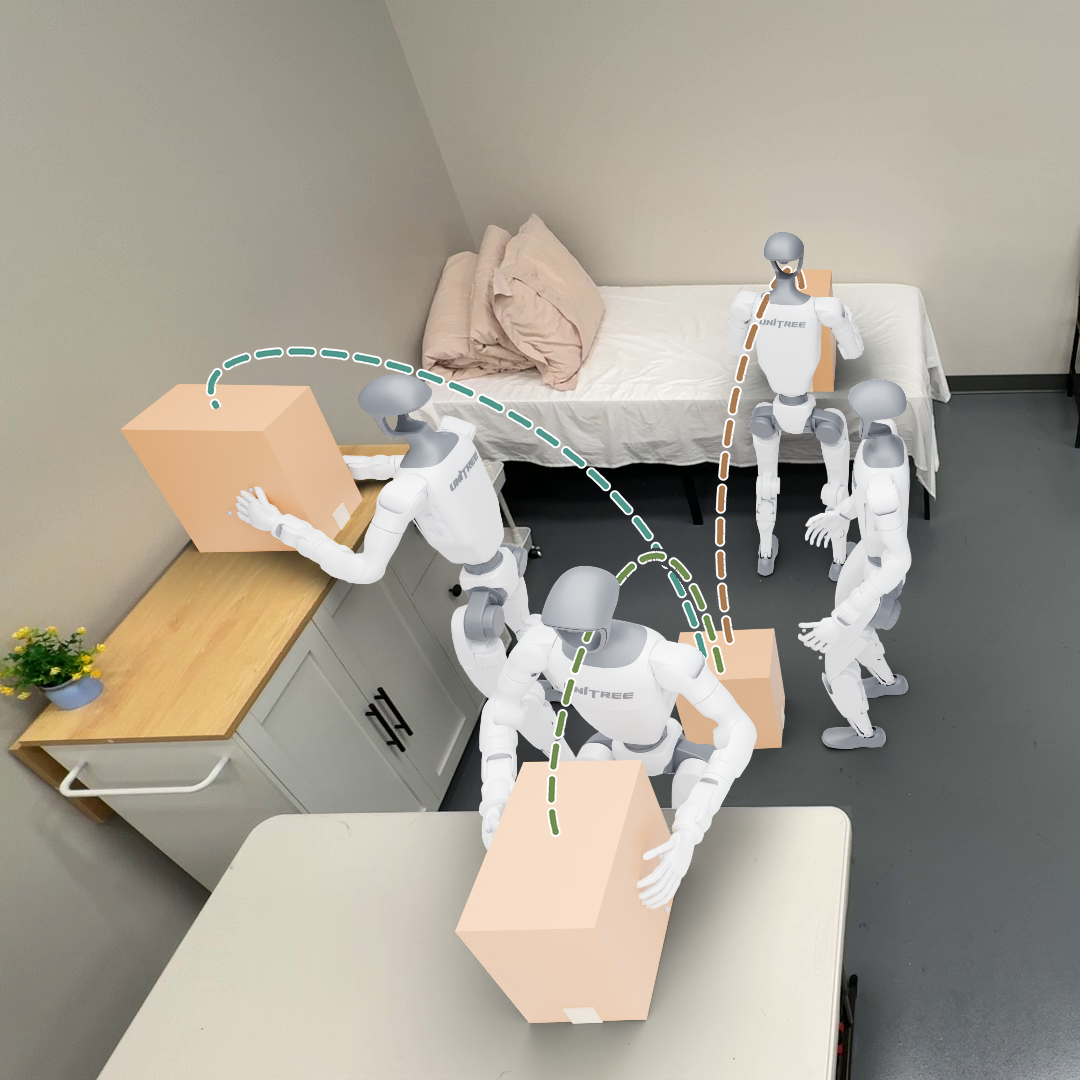}
        \\[4pt]
        \scriptsize
        \setlength{\tabcolsep}{3pt}
        \begin{tabular}{lr}
            \toprule
            Task & SR \\
            \midrule
            Carry Box To Desk & $100\%$ \\
            Carry Box To Bed & $90\%$ \\
            Carry Box To Cabinet & $90\%$ \\
            Carry Tripod & $100\%$ \\
            Kick Box & $90\%$ \\
            Sit Down & $85\%$ \\
            \bottomrule
        \end{tabular}
    \end{minipage}\hfill
    \begin{minipage}[c]{0.72\linewidth}
        \centering
        \setlength{\tabcolsep}{1pt}
        \begin{tabular}{@{}cc@{}}
            \includegraphics[width=0.49\linewidth,trim=5896 1412 41 83,clip]{figures/realworld_deployment.pdf} &
            \includegraphics[width=0.49\linewidth,trim=2968 1412 2970 83,clip]{figures/realworld_deployment.pdf} \\
            \includegraphics[width=0.49\linewidth,trim=40 1412 5900 83,clip]{figures/realworld_deployment.pdf} &
            \includegraphics[width=0.49\linewidth,trim=2968 41 2970 1454,clip]{figures/realworld_deployment.pdf} \\
            \includegraphics[width=0.49\linewidth,trim=40 41 5900 1454,clip]{figures/realworld_deployment.pdf} &
            \includegraphics[width=0.49\linewidth,trim=5896 41 41 1454,clip]{figures/realworld_deployment.pdf} \\
        \end{tabular}
    \end{minipage}
    \caption{\textbf{Real-world deployment of CoLM.} Left: the three commanded target box poses, and the success rate over $20$ trials per task. Right: the four tasks executed on the real humanoid.}
    \label{fig:realworld_deployment}
\end{figure}

We deploy \methodname on a Unitree G1 to evaluate whether the framework can generate and execute diverse loco-manipulation tasks from language and spatial constraints in the real world.

\vspace{-1em}
\paragraph{Setup.}
We design four tasks: \emph{Carry Box}, \emph{Carry Tripod}, \emph{Kick Box}, and \emph{Sit Down}, covering hand, foot, and pelvis contact. We estimate the initial object pose using FoundationPose~\citep{foundationpose}, generate a reference, and train a tracker for deployment. In \emph{Carry Box}, we examine the spatial control ability by commanding different target box destinations. All physical object instances are \textbf{unseen in our motion dataset} to test the generalization ability of CoLM. 

\vspace{-1em}
\paragraph{Results.}
Fig.~\ref{fig:realworld_deployment} demonstrates the generated motion and hardware execution across four tasks. $111$ of $120$ trials succeed ($92.5\%$), with $20$ trials per setting and at least $85\%$ SR in each, demonstrating the real-world applicability of CoLM. Deployment details are provided in Appendix~\ref{sec:app-deployment}.

\vspace{-0.5em}
\subsection{Ablation Study}
\label{sec:exp-ablation}
We test the shared interaction objective by ablating field prediction and geometric consistency during generation, and the interaction reward during physical execution.

\vspace{-1em}

\paragraph{Generator interaction modeling.}
We separately remove the IF prediction stream with its reconstruction term, the geometric consistency loss $\mathcal{L}_{\mathrm{cons}}$, or both. Without IF prediction, $\mathcal{L}_{\mathrm{cons}}$ still supervises the field recomputed from body and object trajectories through forward kinematics. Metrics follow Sec.~\ref{sec:exp-generator_metric}.
Table~\ref{tab:generator_main} shows that both components contribute to interaction quality: either removal reduces Contact F1 and Tracking SR; removing both is worst ($56.0\%$ and $71.1\%$ vs.\ $71.2\%$ and $89.9\%$). Without $\mathcal{L}_{\mathrm{cons}}$, foot skating, jitter, and joint-limit violations slightly improve, but Contact F1 and SR fall to $62.0\%$ and $76.4\%$. Thus, smoother motions with fewer joint-limit violations do not necessarily yield successful interaction; both forms of interaction supervision improve execution by explicitly modeling robot-object geometry.

\vspace{-1em}

\paragraph{Tracker interaction reward.}
Removing $r_t^{\mathrm{IF}}$ while retaining body and object tracking rewards reduces SR from $89.9\%$ to $83.2\%$ on the same $100$ clips (Fig.~\ref{fig:tracker_results}). Translation and orientation errors rise from $9.2$\,cm and $8.5^\circ$ to $14.0$\,cm and $15.1^\circ$. The reward benefits all five categories, especially carry ($10.2$-point SR gain). By rewarding reference body-object relative geometry, it complements separate trajectory tracking and encourages coordinated motion.

\vspace{-1em}
\section{Conclusion and Limitations}
\vspace{-0.5em}
We presented \methodname for generating and executing humanoid loco-manipulation from language and spatial constraints. Contact-guided retargeting supplies training data, while an interaction field supports generation and tracking. Experiments demonstrate improved semantic fidelity, contact preservation, and execution success. Real-world demonstrations on the Unitree G1 further validate execution across diverse tasks.

Our framework has three main limitations. First, the tracker cannot reliably correct inaccurate contacts or physical infeasibility in generated reference motions. Second, the generator generalizes mainly within seen object and motion categories and degrades on entirely unseen ones; addressing both requires integrating execution feedback into generation and broadening training coverage. Third, the framework does not support dexterous manipulation requiring fine-grained finger control.

\section*{Acknowledgments}
Siheng Zhao is supported by an Amazon ML PhD Fellowship from the USC + Amazon Center on Secure \& Trusted Machine Learning.

The USC Physical Superintelligence Lab acknowledges generous support from Toyota Research Institute, Dolby, Google DeepMind, Capital One, Nvidia, Bosch, VinMotion, Meta, and Qualcomm, and from NSF grant \#2434460. Yue Wang is also supported by a Powell Research Award.

\bibliography{iclr2027_conference}

@article{mdm,
  title={Human motion diffusion model},
  author={Tevet, Guy and Raab, Sigal and Gordon, Brian and Shafir, Yonatan and Cohen-Or, Daniel and Bermano, Amit H},
  journal={arXiv preprint arXiv:2209.14916},
  year={2022}
}

@inproceedings{mld,
  title={Executing your commands via motion diffusion in latent space},
  author={Chen, Xin and Jiang, Biao and Liu, Wen and Huang, Zilong and Fu, Bin and Chen, Tao and Yu, Gang},
  booktitle={2023 IEEE/CVF Conference on Computer Vision and Pattern Recognition (CVPR)},
  pages={18000--18010},
  year={2023},
  organization={IEEE}
}

@article{motiondiffuse,
  title={Motiondiffuse: Text-driven human motion generation with diffusion model},
  author={Zhang, Mingyuan and Cai, Zhongang and Pan, Liang and Hong, Fangzhou and Guo, Xinying and Yang, Lei and Liu, Ziwei},
  journal={IEEE transactions on pattern analysis and machine intelligence},
  volume={46},
  number={6},
  pages={4115--4128},
  year={2024},
  publisher={IEEE}
}

@inproceedings{hoi-diff,
  title={Hoi-diff: Text-driven synthesis of 3d human-object interactions using diffusion models},
  author={Peng, Xiaogang and Xie, Yiming and Wu, Zizhao and Jampani, Varun and Sun, Deqing and Jiang, Huaizu},
  booktitle={2025 IEEE/CVF Conference on Computer Vision and Pattern Recognition Workshops (CVPRW)},
  pages={2869--2879},
  year={2025},
  organization={IEEE}
}

@inproceedings{cg-hoi,
  title={Cg-hoi: Contact-guided 3d human-object interaction generation},
  author={Diller, Christian and Dai, Angela},
  booktitle={2024 IEEE/CVF Conference on Computer Vision and Pattern Recognition (CVPR)},
  pages={19888--19901},
  year={2024},
  organization={IEEE}
}

@inproceedings{chois,
  title={Controllable human-object interaction synthesis},
  author={Li, Jiaman and Clegg, Alexander and Mottaghi, Roozbeh and Wu, Jiajun and Puig, Xavier and Liu, C Karen},
  booktitle={European Conference on Computer Vision},
  pages={54--72},
  year={2024},
  organization={Springer}
}

@inproceedings{interdiff,
  title={Interdiff: Generating 3d human-object interactions with physics-informed diffusion},
  author={Xu, Sirui and Li, Zhengyuan and Wang, Yu-Xiong and Gui, Liang-Yan},
  booktitle={2023 IEEE/CVF International Conference on Computer Vision (ICCV)},
  pages={14882--14894},
  year={2023},
  organization={IEEE}
}

@article{kimodo,
  title={Kimodo: Scaling controllable human motion generation},
  author={Rempe, Davis and Petrovich, Mathis and Yuan, Ye and Zhang, Haotian and Peng, Xue Bin and Jiang, Yifeng and Wang, Tingwu and Iqbal, Umar and Minor, David and de Ruyter, Michael and others},
  journal={arXiv preprint arXiv:2603.15546},
  year={2026}
}

@article{textop,
  title={Textop: Real-time interactive text-driven humanoid robot motion generation and control},
  author={Xie, Weiji and Zheng, Jiakun and Han, Jinrui and Shi, Jiyuan and Zhang, Weinan and Bai, Chenjia and Li, Xuelong},
  journal={arXiv preprint arXiv:2602.07439},
  year={2026}
}

@article{from-w1,
  title={From-w1: Towards general humanoid whole-body control with language instructions},
  author={Li, Peng and Zhuang, Zihan and Gao, Yangfan and Dong, Yi and Li, Sixian and Jiang, Changhao and Dou, Shihan and Xi, Zhiheng and Zhou, Enyu and Huang, Jixuan and others},
  journal={arXiv preprint arXiv:2601.12799},
  year={2026}
}

@inproceedings{uh-1,
  title={Universal humanoid robot pose learning from internet human videos},
  author={Mao, Jiageng and Zhao, Siheng and Song, Siqi and Hong, Chuye and Shi, Tianheng and Ye, Junjie and Zhang, Mingtong and Geng, Haoran and Malik, Jitendra and Guizilini, Vitor and others},
  booktitle={2025 IEEE-RAS 24th International Conference on Humanoid Robots (Humanoids)},
  pages={1--8},
  year={2025},
  organization={IEEE}
}

@article{dreamcontrol,
  title={Dreamcontrol: Human-inspired whole-body humanoid control for scene interaction via guided diffusion},
  author={Kalaria, Dvij and Harithas, Sudarshan S and Katara, Pushkal and Kwak, Sangkyung and Bhagat, Sarthak and Sastry, Shankar and Sridhar, Srinath and Vemprala, Sai and Kapoor, Ashish and Huang, Jonathan Chung-Kuan},
  journal={arXiv preprint arXiv:2509.14353},
  year={2025}
}

@article{hdmi,
  title={Hdmi: Learning interactive humanoid whole-body control from human videos},
  author={Weng, Haoyang and Li, Yitang and Sobanbabu, Nikhil and Wang, Zihan and Luo, Zhengyi and He, Tairan and Ramanan, Deva and Shi, Guanya},
  journal={arXiv preprint arXiv:2509.16757},
  year={2025}
}

@article{grail,
  title={GRAIL: Generating Humanoid Loco-Manipulation from 3D Assets and Video Priors},
  author={Xie, Tianyi and Zhang, Haotian and Park, Jinhyung and Wang, Zi and Wen, Bowen and Li, Jiefeng and Li, Xueting and Ben, Qingwei and Weng, Haoyang and Ye, Yufei and others},
  journal={arXiv preprint arXiv:2606.05160},
  year={2026}
}

@misc{ladderman,
      title={LadderMan: Learning Humanoid Perceptive Ladder Climbing}, 
      author={Siheng Zhao and Yuanhang Zhang and Ziqi Lu and Pieter Abbeel and Rocky Duan and Koushil Sreenath and Yue Wang and C. Karen Liu and Guanya Shi},
      year={2026},
      eprint={2606.05873},
      archivePrefix={arXiv},
      primaryClass={cs.RO},
      url={https://arxiv.org/abs/2606.05873}, 
}

@article{vlk,
  title={VLK: Learning Humanoid Loco-Manipulation from Synthetic Interactions in Reconstructed Scenes},
  author={Wang, Yen-Jen and Li, Jiaman and Chen, Sirui and Truong, Takara E and Xu, Pei and Abbeel, Pieter and Duan, Rocky and Sreenath, Koushil and Kanazawa, Angjoo and Sferrazza, Carmelo and others},
  journal={arXiv preprint arXiv:2606.30645},
  year={2026}
}

@article{opt2skill,
  title={Opt2skill: Imitating dynamically-feasible whole-body trajectories for versatile humanoid loco-manipulation},
  author={Liu, Fukang and Gu, Zhaoyuan and Cai, Yilin and Zhou, Ziyi and Jung, Hyunyoung and Jang, Jaehwi and Zhao, Shijie and Ha, Sehoon and Chen, Yue and Xu, Danfei and others},
  journal={IEEE Robotics and Automation Letters},
  year={2025},
  publisher={IEEE}
}

@article{homie,
  title={Homie: Humanoid loco-manipulation with isomorphic exoskeleton cockpit},
  author={Ben, Qingwei and Jia, Feiyu and Zeng, Jia and Dong, Junting and Lin, Dahua and Pang, Jiangmiao},
  journal={arXiv preprint arXiv:2502.13013},
  year={2025}
}

@article{omnih2o,
  title={Omnih2o: Universal and dexterous human-to-humanoid whole-body teleoperation and learning},
  author={He, Tairan and Luo, Zhengyi and He, Xialin and Xiao, Wenli and Zhang, Chong and Zhang, Weinan and Kitani, Kris and Liu, Changliu and Shi, Guanya},
  journal={arXiv preprint arXiv:2406.08858},
  year={2024}
}

@article{twist2,
  title={Twist2: Scalable, portable, and holistic humanoid data collection system},
  author={Ze, Yanjie and Zhao, Siheng and Wang, Weizhuo and Kanazawa, Angjoo and Duan, Rocky and Abbeel, Pieter and Shi, Guanya and Wu, Jiajun and Liu, C Karen},
  journal={arXiv preprint arXiv:2511.02832},
  year={2025}
}

@inproceedings{behave,
  title={Behave: Dataset and method for tracking human object interactions},
  author={Bhatnagar, Bharat Lal and Xie, Xianghui and Petrov, Ilya A and Sminchisescu, Cristian and Theobalt, Christian and Pons-Moll, Gerard},
  booktitle={2022 IEEE/CVF Conference on Computer Vision and Pattern Recognition (CVPR)},
  pages={15914--15925},
  year={2022},
  organization={IEEE}
}

@article{omomo,
  title={Object motion guided human motion synthesis},
  author={Li, Jiaman and Wu, Jiajun and Liu, C Karen},
  journal={ACM Transactions on Graphics (TOG)},
  volume={42},
  number={6},
  pages={1--11},
  year={2023},
  publisher={ACM New York, NY, USA}
}

@inproceedings{interact,
  title={Interact: Advancing large-scale versatile 3d human-object interaction generation},
  author={Xu, Sirui and Li, Dongting and Zhang, Yucheng and Xu, Xiyan and Long, Qi and Wang, Ziyin and Lu, Yunzhi and Dong, Shuchang and Jiang, Hezi and Gupta, Akshat and others},
  booktitle={2025 IEEE/CVF Conference on Computer Vision and Pattern Recognition (CVPR)},
  pages={7048--7060},
  year={2025},
  organization={IEEE}
}

@inproceedings{intercap,
  title={InterCap: Joint markerless 3D tracking of humans and objects in interaction},
  author={Huang, Yinghao and Taheri, Omid and Black, Michael J and Tzionas, Dimitrios},
  booktitle={DAGM German Conference on Pattern Recognition},
  pages={281--299},
  year={2022},
  organization={Springer}
}

@inproceedings{chairs,
  title={Full-body articulated human-object interaction},
  author={Jiang, Nan and Liu, Tengyu and Cao, Zhexuan and Cui, Jieming and Zhang, Zhiyuan and Chen, Yixin and Wang, He and Zhu, Yixin and Huang, Siyuan},
  booktitle={2023 IEEE/CVF International Conference on Computer Vision (ICCV)},
  pages={9331--9342},
  year={2023},
  organization={IEEE}
}

@inproceedings{neuraldome,
  title={Neuraldome: A neural modeling pipeline on multi-view human-object interactions},
  author={Zhang, Juze and Luo, Haimin and Yang, Hongdi and Xu, Xinru and Wu, Qianyang and Shi, Ye and Yu, Jingyi and Xu, Lan and Wang, Jingya},
  booktitle={2023 IEEE/CVF Conference on Computer Vision and Pattern Recognition (CVPR)},
  pages={8834--8845},
  year={2023},
  organization={IEEE}
}

@inproceedings{imhd,
  title={I'm hoi: Inertia-aware monocular capture of 3d human-object interactions},
  author={Zhao, Chengfeng and Zhang, Juze and Du, Jiashen and Shan, Ziwei and Wang, Junye and Yu, Jingyi and Wang, Jingya and Xu, Lan},
  booktitle={2024 IEEE/CVF Conference on Computer Vision and Pattern Recognition (CVPR)},
  pages={729--741},
  year={2024},
  organization={IEEE}
}

@article{gmr,
  title={Retargeting matters: General motion retargeting for humanoid motion tracking},
  author={Araujo, Joao Pedro and Ze, Yanjie and Xu, Pei and Wu, Jiajun and Liu, C Karen},
  journal={arXiv preprint arXiv:2510.02252},
  year={2025}
}

@article{resmimic,
  title={Resmimic: From general motion tracking to humanoid whole-body loco-manipulation via residual learning},
  author={Zhao, Siheng and Ze, Yanjie and Wang, Yue and Liu, C Karen and Abbeel, Pieter and Shi, Guanya and Duan, Rocky},
  journal={arXiv preprint arXiv:2510.05070},
  year={2025}
}

@inproceedings{sim2realbox,
  title={Sim-to-real learning for humanoid box loco-manipulation},
  author={Dao, Jeremy and Duan, Helei and Fern, Alan},
  booktitle={2024 IEEE International Conference on Robotics and Automation (ICRA)},
  pages={16930--16936},
  year={2024},
  organization={IEEE}
}

@inproceedings{clip,
  title={Learning transferable visual models from natural language supervision},
  author={Radford, Alec and Kim, Jong Wook and Hallacy, Chris and Ramesh, Aditya and Goh, Gabriel and Agarwal, Sandhini and Sastry, Girish and Askell, Amanda and Mishkin, Pamela and Clark, Jack and others},
  booktitle={International conference on machine learning},
  pages={8748--8763},
  year={2021},
  organization={PmLR}
}

@inproceedings{bps,
  title={Efficient learning on point clouds with basis point sets},
  author={Prokudin, Sergey and Lassner, Christoph and Romero, Javier},
  booktitle={2019 IEEE/CVF International Conference on Computer Vision Workshop (ICCVW)},
  pages={3072--3081},
  year={2019},
  organization={IEEE}
}

@article{ddpm,
  title={Denoising diffusion probabilistic models},
  author={Ho, Jonathan and Jain, Ajay and Abbeel, Pieter},
  journal={Advances in neural information processing systems},
  volume={33},
  pages={6840--6851},
  year={2020}
}

@article{transformer,
  title={Attention is all you need},
  author={Vaswani, Ashish and Shazeer, Noam and Parmar, Niki and Uszkoreit, Jakob and Jones, Llion and Gomez, Aidan N and Kaiser, {\L}ukasz and Polosukhin, Illia},
  journal={Advances in neural information processing systems},
  volume={30},
  year={2017}
}

@article{ppo,
  title={Proximal policy optimization algorithms},
  author={Schulman, John and Wolski, Filip and Dhariwal, Prafulla and Radford, Alec and Klimov, Oleg},
  journal={arXiv preprint arXiv:1707.06347},
  year={2017}
}

@article{omniretarget,
  title={Omniretarget: Interaction-preserving data generation for humanoid whole-body loco-manipulation and scene interaction},
  author={Yang, Lujie and Huang, Xiaoyu and Wu, Zhen and Kanazawa, Angjoo and Abbeel, Pieter and Sferrazza, Carmelo and Liu, C Karen and Duan, Rocky and Shi, Guanya},
  journal={arXiv preprint arXiv:2509.26633},
  year={2025}
}

@inproceedings{tmr,
  title={TMR: Text-to-motion retrieval using contrastive 3D human motion synthesis},
  author={Petrovich, Mathis and Black, Michael J and Varol, G{\"u}l},
  booktitle={2023 IEEE/CVF International Conference on Computer Vision (ICCV)},
  pages={9454--9463},
  year={2023},
  organization={IEEE}
}

@article{skillblender,
  title={Skillblender: Towards versatile humanoid whole-body loco-manipulation via skill blending},
  author={Kuang, Yuxuan and Geng, Haoran and Elhafsi, Amine and Do, Tan-Dzung and Abbeel, Pieter and Malik, Jitendra and Pavone, Marco and Wang, Yue},
  journal={arXiv preprint arXiv:2506.09366},
  year={2025}
}

@article{falcon,
  title={Falcon: Learning force-adaptive humanoid loco-manipulation},
  author={Zhang, Yuanhang and Yuan, Yifu and Gurunath, Prajwal and Gupta, Ishita and Omidshafiei, Shayegan and Agha-mohammadi, Ali-akbar and Vazquez-Chanlatte, Marcell and Pedersen, Liam and He, Tairan and Shi, Guanya},
  journal={arXiv preprint arXiv:2505.06776},
  year={2025}
}

@inproceedings{mujoco,
  title={Mujoco: A physics engine for model-based control},
  author={Todorov, Emanuel and Erez, Tom and Tassa, Yuval},
  booktitle={2012 IEEE/RSJ international conference on intelligent robots and systems},
  pages={5026--5033},
  year={2012},
  organization={IEEE}
}

@article{mjlab,
  title={mjlab: A lightweight framework for gpu-accelerated robot learning},
  author={Zakka, Kevin and Liao, Qiayuan and Yi, Brent and Lay, Louis Le and Sreenath, Koushil and Abbeel, Pieter},
  journal={arXiv preprint arXiv:2601.22074},
  year={2026}
}

@article{coacd,
  title={Approximate convex decomposition for 3d meshes with collision-aware concavity and tree search},
  author={Wei, Xinyue and Liu, Minghua and Ling, Zhan and Su, Hao},
  journal={ACM Transactions on Graphics (TOG)},
  volume={41},
  number={4},
  pages={1--18},
  year={2022},
  publisher={ACM New York, NY, USA}
}

@article{osqp,
  title={OSQP: an operator splitting solver for quadratic programs: B. Stellato et al.},
  author={Stellato, Bartolomeo and Banjac, Goran and Goulart, Paul and Bemporad, Alberto and Boyd, Stephen},
  journal={Mathematical Programming Computation},
  volume={12},
  number={4},
  pages={637--672},
  year={2020},
  publisher={Springer}
}

@inproceedings{iddpm,
  title={Improved denoising diffusion probabilistic models},
  author={Nichol, Alexander Quinn and Dhariwal, Prafulla},
  booktitle={International conference on machine learning},
  pages={8162--8171},
  year={2021},
  organization={PmLR}
}

@article{cfg,
  title={Classifier-free diffusion guidance},
  author={Ho, Jonathan and Salimans, Tim},
  journal={arXiv preprint arXiv:2207.12598},
  year={2022}
}

@article{distilbert,
  title={DistilBERT, a distilled version of BERT: smaller, faster, cheaper and lighter},
  author={Sanh, Victor and Debut, Lysandre and Chaumond, Julien and Wolf, Thomas},
  journal={arXiv preprint arXiv:1910.01108},
  year={2019}
}

@inproceedings{smplx,
  title={Expressive body capture: 3d hands, face, and body from a single image},
  author={Pavlakos, Georgios and Choutas, Vasileios and Ghorbani, Nima and Bolkart, Timo and Osman, Ahmed AA and Tzionas, Dimitrios and Black, Michael J},
  booktitle={Proceedings of the IEEE/CVF conference on computer vision and pattern recognition},
  pages={10975--10985},
  year={2019}
}

@article{smplh,
  title={Embodied hands: Modeling and capturing hands and bodies together},
  author={Romero, Javier and Tzionas, Dimitrios and Black, Michael J},
  journal={arXiv preprint arXiv:2201.02610},
  year={2022}
}

@inproceedings{humanml3d,
  title={Generating diverse and natural 3d human motions from text},
  author={Guo, Chuan and Zou, Shihao and Zuo, Xinxin and Wang, Sen and Ji, Wei and Li, Xingyu and Cheng, Li},
  booktitle={2022 IEEE/CVF Conference on Computer Vision and Pattern Recognition (CVPR)},
  pages={5142--5151},
  year={2022},
  organization={IEEE}
}

@article{fid,
  title={Gans trained by a two time-scale update rule converge to a local nash equilibrium},
  author={Heusel, Martin and Ramsauer, Hubert and Unterthiner, Thomas and Nessler, Bernhard and Hochreiter, Sepp},
  journal={Advances in neural information processing systems},
  volume={30},
  year={2017}
}

@inproceedings{foundationpose,
  title={Foundationpose: Unified 6d pose estimation and tracking of novel objects},
  author={Wen, Bowen and Yang, Wei and Kautz, Jan and Birchfield, Stan},
  booktitle={2024 IEEE/CVF Conference on Computer Vision and Pattern Recognition (CVPR)},
  pages={17868--17879},
  year={2024},
  organization={IEEE}
}

@misc{omg,
      title={OMG: Omni-Modal Motion Generation for Generalist Humanoid Control}, 
      author={Siqiao Huang and Kun-Ying Lee and Dongming Qiao and Guanqi He and Zhenyu Wang and Yitang Li and Shaoting Zhu and Hang Zhao},
      year={2026},
      eprint={2606.10340},
      archivePrefix={arXiv},
      primaryClass={cs.RO},
      url={https://arxiv.org/abs/2606.10340}, 
}

@article{hiphi,
  title={{HiPHI}: A large-scale benchmark for high-precision human motion and object-interaction},
  author={Ji, Jiahao and Ma, Ji and Zhang, Runhan and Yu, Runyi and Wang, Wenjia and Chi, Weiheng and Peng, Qianqian and Yan, Weichao and Gu, Yongfei and Tian, Ye and Wu, Ting and Li, Longwei and Yuan, Chun and Dai, Ruoli and Han, Lei},
  journal={arXiv preprint arXiv:2608.16222},
  year={2026},
  url={https://arxiv.org/abs/2608.16222}
}
\bibliographystyle{iclr2027_conference}

\clearpage
\appendix
\section*{Appendix}
\section{Dataset Construction and Retargeting}
\label{sec:app-dataset}

\subsection{Data Sources, Annotations, and Statistics}
\label{sec:app-dataset_sources}

\paragraph{Sources and composition.}
We resample six InterAct-unified human-object datasets~\citep{interact} to 30\,fps:
OMOMO, CHAIRS, and InterCap use SMPL-X~\citep{smplx}; BEHAVE, NeuralDome, and IMHD use
SMPL-H~\citep{smplh}. Table~\ref{tab:dataset_sources} gives per-source statistics. The corpus contains
2,350,676 frames and 86 unique object names; matching names across sources may refer to different
meshes. Sequence durations have median 6.7\,s and 95th percentile 14.1\,s. Excluding 43 clips shorter than
40 frames leaves 10,369 for generator training and evaluation (Appendix~\ref{sec:app-generator_representation}).

\begin{table}[!htbp]
    \centering
    \small
    \caption{Per-source statistics of our curated corpus. Objects are source-specific instances; shares are based on sequence counts. Durations and mean lengths are rounded.}
    \label{tab:dataset_sources}
    \begin{tabular}{lrrrrr}
        \toprule
        Source & Sequences & Share & Objects & Hours & Mean length (s) \\
        \midrule
        OMOMO~\citep{omomo} & $4{,}890$ & $47.0\%$ & $13$ & $8.4$ & $6.2$ \\
        BEHAVE~\citep{behave} & $1{,}766$ & $17.0\%$ & $18$ & $4.1$ & $8.3$ \\
        CHAIRS~\citep{chairs} & $1{,}502$ & $14.4\%$ & $32$ & $3.7$ & $8.9$ \\
        NeuralDome~\citep{neuraldome} & $1{,}491$ & $14.3\%$ & $20$ & $3.8$ & $9.1$ \\
        IMHD~\citep{imhd} & $595$ & $5.7\%$ & $9$ & $1.5$ & $9.1$ \\
        InterCap~\citep{intercap} & $168$ & $1.6\%$ & $6$ & $0.3$ & $7.1$ \\
        \midrule
        Total & $10{,}412$ & $100\%$ & $98$ & $21.8$ & $7.5$ \\
        \bottomrule
    \end{tabular}
\end{table}
\vspace{-1em}

\paragraph{Text annotations.}
InterAct supplies segmentation and three descriptions (original, paraphrased, shortened) for all
sources except OMOMO, which retains its original segmentation and single description.
Training uniformly samples one description per clip.
\vspace{-1em}

\paragraph{Categories.}
Figure~\ref{fig:dataset_distribution} groups objects by name keywords into Chairs (chairs, stools,
sofas), Boxes (boxes, cases, bags, trash cans), Tables (tables, desks), Stands (tripods, clothes stands,
floor lamps), Equipments (sports gear and tools, including bats, balls, pans, dumbbells), Monitors
(monitors, keyboards), and Other. The main verb assigns Carry (lift, hold, walk, put, pick),
Sit (sit, lie, lean), Handle (grab, use, swing, rotate), Push (push, shift), Pull (pull, drag), Kick,
or Other (e.g., stand, bend). Ring centers report corpus totals.
\vspace{-1em}

\paragraph{Train/test split.}
All stages share 600 held-out clips, stratified by source with a nominal 5\% allocation and priority
for coverage of every object and main verb within each source. The main verb is the first verb in
the part-of-speech-tagged description. Adjusting allocations to total 600 yields 244 OMOMO,
111 BEHAVE, 97 NeuralDome, 75 CHAIRS, 43 IMHD, and 30 InterCap clips.

\subsection{Body Retargeting and Contact Extraction}
\label{sec:app-retarget}

\paragraph{Body retargeting.}
GMR~\citep{gmr} provides joint angles $\bar q_t\in\mathbb{R}^{29}$ while leaving the object trajectory
unchanged. Before refining $q_t$, we apply a zero-phase second-order Butterworth filter at 5\,Hz to
base translation and orientation, align quaternion signs, and renormalize. Root height is corrected
using smoothed maximum foot penetration; this base trajectory is then fixed.
\vspace{-1em}

\paragraph{Contact extraction.}
Each human-mesh vertex is assigned to its nearest body joint in the first frame, defining the hands,
arms, shoulders, knees, feet, and pelvis. In object-local coordinates, a KD-tree marks vertices
within 3\,cm of the object mesh; a part is in contact if any assigned vertex qualifies.
Refinement uses hands, feet, and pelvis contacts lasting at least five frames. For contacting part
$p\in\mathcal{C}_t$, $g_t^p$ is the mean of its nearest object-surface points, filtered within each
contact episode at 2.5\,Hz (the median is used for episodes too short to filter).
Pelvis contacts affect object alignment only. Let $x_t^p(q_t)$ denote the robot's world-space contact point.

\subsection{Contact-Guided Refinement}
\label{sec:app-retarget_refinement}
\paragraph{Object alignment.}
Keeping recorded orientation $R_t$ fixed, we optimize object translation $o_t$ to align its contact points with the retargeted body:
\begin{equation}
\min_{{o_t}}
\sum_t w_t \left\|o_t-\hat o_t\right\|_2^2
+
w_o \sum_t \left\|o_{t-1}-2o_t+o_{t+1}\right\|_2^2,
\qquad
\hat o_t = \frac{\sum_{p\in\mathcal{H}_t} n_p\left(x_t^p(\bar q_t) - R_t g_t^p\right)}{\sum_{p\in\mathcal{H}_t} n_p}.
\end{equation}
$\mathcal{H}_t$ contains the holding hands, and $n_p$ counts each hand's contact frames,
weighting sustained grasps more heavily. Noncontact targets copy the nearest contact target in time.
Weights are in Table~\ref{tab:retarget_weights}; each coordinate is solved as a linear system.

For contact sequences without a holding hand (e.g., sitting or foot pushing), we offset the recorded trajectory $o_t^{\mathrm{src}}$ by a constant:
\begin{equation}
o_t=o_t^{\mathrm{src}}+\Delta o,\qquad
\Delta o=\frac{\sum_t\sum_{p\in\mathcal{C}_t}n_p
\left[x_t^p(\bar q_t)-R_tg_t^p-o_t^{\mathrm{src}}\right]}
{\sum_t\sum_{p\in\mathcal{C}_t}n_p},
\end{equation}
where $n_p$ counts the contact frames of part $p$. The offset preserves recorded object displacements. Both procedures give world-space targets
$c_t^p=o_t+R_tg_t^p$.
\vspace{-1em}

\paragraph{Joint refinement.}
With object and corrected base trajectories fixed, we optimize all $29$ joint angles and nonpenetration slacks across the sequence:
\begin{equation}
\min_{\{q_t\},\,\{s_{t,g}\}}
E_{\mathrm{con}}
+ E_{\mathrm{reg}}
+ E_{\mathrm{smo}}
+ E_{\mathrm{foot}}
+ w_s \sum_{t,g} s_{t,g}^2
\quad
\text{s.t.}\quad
d_{t,g} \ge -\tau_g - s_{t,g},
\qquad
s_{t,g} \ge 0.
\end{equation}

\begin{equation*}
\begin{aligned}
E_{\mathrm{con}}
&=
w_c \sum_t \sum_{p \in \mathcal{C}_t^{\mathrm{limb}}}
\left\|x_t^p(q_t) - c_t^p\right\|^2,
&
E_{\mathrm{smo}}
&=
w_a \sum_t
\left\|q_{t-1} - 2q_t + q_{t+1}\right\|^2,
\\[2pt]
E_{\mathrm{reg}}
&=
\sum_t
\left\|q_t - \bar q_t\right\|_{\Lambda_t}^2,
&
E_{\mathrm{foot}}
&=
w_f \sum_f \sum_e \sum_{t \in \mathcal{S}_{f,e}}
\left\|y_t^f - a^{f,e}\right\|^2.
\end{aligned}
\end{equation*}
\vspace{-1em}

\paragraph{Objective weights and regularization.}
$\mathcal{C}_t^{\mathrm{limb}}$ contains hand and foot contacts; pelvis contacts do not enter joint
refinement. Table~\ref{tab:retarget_weights} gives all weights, including the diagonal reference penalty
$\|v\|_{\Lambda_t}^2=v^\top\Lambda_t v$. Convolving the binary contact mask with $[1,2,3,2,1]/9$ and
clipping to $[0,1]$ produces an envelope that ramps contact weights and freed-arm regularization.

\begin{table}[t]
    \centering
    \small
    \caption{Weights used for contact-guided retargeting. The diagonal entries of $\Lambda_t$ specify joint-dependent reference penalties.}
    \label{tab:retarget_weights}
    \begin{tabular}{llr}
        \toprule
        Stage & Term or joint group & Weight \\
        \midrule
        Object alignment & Contact / noncontact target ($w_t$) & $1 / 0.1$ \\
                         & Temporal smoothness ($w_o$) & $8$ \\
        \midrule
        Joint refinement & Contact ($w_c$) & $1$ \\
                         & Temporal smoothness ($w_a$) & $40$ \\
                         & Stance-foot stabilization ($w_f$) & $200$ \\
                         & Nonpenetration slack ($w_s$) & $10^3$ \\
        \midrule
        Reference ($\Lambda_t$) & Waist / torso & $50$ \\
                         & Noncontacting joints and grasping-hand wrists & $2.0$ \\
                         & Contacting-arm shoulder and elbow joints & $0.02$ \\
                         & Stance-foot leg joints & $0.1$ \\
        \bottomrule
    \end{tabular}
\end{table}
\vspace{-1em}

\paragraph{Foot stabilization.}
A GMR foot is in stance when its horizontal displacement is below 0.01\,m/frame and its height is
within 0.05\,m of its minimum. Runs separated by more than four frames are distinct; runs shorter than
three frames are discarded. Each episode $\mathcal{S}_{f,e}$ has its own median horizontal anchor
$a^{f,e}\in\mathbb{R}^2$. The current foot position $y_t^f$ is horizontal, and its Jacobian acts only
on that leg's joints.
\vspace{-1em}

\paragraph{Nonpenetration constraints.}
MuJoCo's \texttt{mj\_geomDistance}~\citep{mujoco} evaluates signed distances $d_{t,g}$ on convex-decomposed
geometry. Tolerances are 0.01\,m for robot--object pairs (including grasping forearms) and 0.003\,m
for foot--floor pairs, with quadratic slack penalties. Robot geometries are prefiltered within
0.2\,m of the object along the GMR trajectory; object constraints activate within a 0.05\,m margin
at each iteration.
\vspace{-1em}

\paragraph{Solver.}
We use $8$ sequential quadratic programming iterations, re-linearizing signed distances at each pose and solving sparse subproblems with OSQP~\citep{osqp} at tolerance $10^{-4}$. Updates obey $|\Delta q_{t,j}|\leq 0.3$~rad and joint limits $q_{\mathrm{lo},j}\leq q_{t,j}+\Delta q_{t,j}\leq q_{\mathrm{hi},j}$. Smoothness is enforced by the objective, without post-filtering.

\section{CoLM-Generator Details}
\label{sec:app-generator}

\subsection{Motion Representation and Preprocessing}
\label{sec:app-generator_representation}

\paragraph{Canonical frame.}
Sequences use a Z-up frame obtained by removing the initial root yaw and horizontal position,
without shifting height. The same transform is applied to body and object. Rotations and velocities
use this frame; joint positions are root-relative in $XY$ and absolute in $Z$. Object poses are
canonical-frame quantities, and the interaction field is object-local.
\vspace{-1em}

\paragraph{Features.}
Table~\ref{tab:generator_features} defines the channels. G1 has $J=30$ links (pelvis plus 29 actuated),
with $12J+9=369$ body and $504$ total features. The 22-joint SMPL-H variant has $273$ body and
$408$ total features; object and field channels are unchanged. Only root translation and link
rotations are decoded; other body channels provide auxiliary supervision.
\vspace{-1em}

\paragraph{Decoding to joint angles.}
For each link $l$ with URDF parent
$\mathrm{pa}(l)$, joint-origin rotation $\mathbf{R}^{\mathrm{org}}_l$, and axis $\mathbf{a}_l$, compute
$\mathbf{R}^{\mathrm{ax}}_{t,l}=(\mathbf{R}^{\mathrm{org}}_l)^\top
(\mathbf{R}^{\mathrm{pa}(l)}_t)^\top\mathbf{R}^l_t$ and
$q^l_t=\log(\mathbf{R}^{\mathrm{ax}}_{t,l})^\vee\cdot\mathbf{a}_l$.
The projection yields 29 hinge angles, discarding off-axis residuals without inverse kinematics,
joint-limit clipping, smoothing, or re-grounding. Root position channels and pelvis rotation supply
the root pose. Evaluation and tracking share the resulting 43-dimensional root/joint/object trajectory
(Appendix~\ref{sec:app-eval_setup}).

\begin{table}[!htbp]
    \centering
    \small
    \caption{Per-frame generator features. Dimensions are given for $J$ body links; the total is $504$ for G1.}
    \label{tab:generator_features}
    \begin{tabular}{llr>{\raggedright\arraybackslash}p{0.49\linewidth}}
        \toprule
        Block & Feature & Dim. & Definition \\
        \midrule
        Body & Root position & $3$ & Canonical-frame root translation. \\
             & Heading & $2$ & $[\cos\psi_t,\sin\psi_t]$, where $\psi_t$ is root yaw. \\
             & Joint positions & $3J$ & Root-relative $XY$ and absolute height. \\
             & Joint rotations & $6J$ & Global link rotations in the 6D representation. \\
             & Joint velocities & $3J$ & $30(p_{t+1}-p_t)$ from global link positions; zero at the final frame. \\
             & Foot contacts & $4$ & Ankle/toe indicators: $z<0.08$\,m and $v_{xy}<0.25$\,m/s. \\
        Object & Pose & $9$ & 6D rotation followed by translation. \\
               & Velocity & $9$ & Unscaled forward difference of the pose features, not linear or angular velocity; zero at the final frame. \\
        Interaction & Field & $117$ & Eq.~\ref{eq:field} with $K=15$ keypoints and $M=24$ anchors, flattened. \\
        \bottomrule
    \end{tabular}
\end{table}
\vspace{-1em}

\paragraph{Interaction field.}
The $K=15$ body keypoints are the pelvis and the left and right hips, knees, ankles, feet, shoulders, elbows, and hands, taken at link origins without palm offsets. The $M=24$ object anchors are selected from $4096$ surface samples in each mesh's rest frame by greedy farthest-point sampling, initialized at the point farthest from their centroid. Anchor positions and ordering are fixed across all sequences of the object. For numerical stability, the inverse-distance weights in Eq.~\ref{eq:field} are implemented as
\begin{equation}
    a_{ij}=\frac{1}{1.5\lVert v_i-v_j\rVert+\varepsilon},\quad
    a_{ii}=0,\quad
    W_{ij}=\frac{a_{ij}}{\sum_k a_{ik}},\quad
    L=V-WV,\qquad \varepsilon=10^{-6}.
    \label{eq:generator_stable_field}
\end{equation}
The regularizer bounds coincident-point weights; fixed identities and dense weights avoid connectivity
changes. Row normalization removes joint translation, and object-local coordinates remove global object pose.
\vspace{-1em}

\paragraph{Normalization.}
Each feature channel is normalized using its mean and standard deviation over training-split frames, including the zero velocities at final frames. Channels with standard deviation below $10^{-4}$ use scale $1$.
\vspace{-1em}

\paragraph{Sequence length.}
Sequences shorter than $40$ frames are excluded from generator training and evaluation, and sequences longer than $300$ frames are truncated to their first $300$ frames. Batches are zero-padded to their longest sequence. A validity mask excludes padded frames from encoder attention, cross-attention memory, and all losses; spatial conditions are applied only to valid frames.

\subsection{Model Architecture}
\label{sec:app-generator_architecture}

\paragraph{Three-stream Transformer.}
Each separately parameterized stream applies input projection, encoding, cross-stream decoding,
further encoding, and output projection. The decoder uses its own stream as queries and the other two, concatenated
along the token axis, as memory with matching validity masks. Conditioning tokens are removed for exchange
and restored afterward. Outputs are concatenated without fusion; widths and layer counts are in
Table~\ref{tab:generator_hyperparameters}.
\vspace{-1em}

\paragraph{Conditioning tokens.}
Timestep, geometry, and text tokens are prepended to every stream with distinct sinusoidal positions.
Text uses projected frozen CLIP~\citep{clip} features. BPS~\citep{bps} uses 1024 shared points sampled
uniformly in a radius-$1$\,m rest-frame ball. Displacements to the nearest mesh points are passed in
metres to an MLP without normalization, preserving scale. Encoder, independent condition-dropout,
and classifier-free guidance~\citep{cfg} settings are in Table~\ref{tab:generator_hyperparameters};
mask embeddings are in Appendix~\ref{sec:app-generator_conditioning}.

\subsection{Training Objectives}
\label{sec:app-generator_training}

\paragraph{Reconstruction loss.}
For clean prediction $\hat{\mathbf{x}}_0$, reconstruction averages squared errors over valid frames and feature-segment channels:
\begin{equation}
    \mathcal{L}_{s}=\frac{\sum_{b,t}\nu_{b,t}\lVert\hat{\mathbf{x}}_{0,b,t}^{s}-\mathbf{x}_{0,b,t}^{s}\rVert_2^2}
    {D_s\sum_{b,t}\nu_{b,t}},
\end{equation}
where $\nu_{b,t}$ masks valid frames and $D_s$ is segment dimension. Conditioned elements are included. We use $\mathcal{L}_{\mathrm{rec}}=\sum_s\lambda_s\mathcal{L}_s$ over body pose, body velocity, foot contact, object pose, object velocity, and interaction field, with $(\lambda_{\mathrm{pose}},\lambda_{\mathrm{vel}},\lambda_{\mathrm{feet}},\lambda_{\mathrm{objpose}},\lambda_{\mathrm{objvel}},\lambda_{\mathrm{if}})=(1,0.1,0.1,2,0.1,0.9)$.
\vspace{-1em}

\paragraph{Geometric consistency loss.}
After de-normalization, forward kinematics reconstructs keypoints from predicted root translation and 6D link rotations. We transform them into the predicted object frame, recompute the field with Eq.~\ref{eq:generator_stable_field}, and compare it with ground truth:
\begin{equation}
    \mathcal{L}_{\mathrm{cons}}=
    \frac{\sum_{b,t}\nu_{b,t}\sum_{k=1}^{K}K\omega_{b,t,k}
    \lVert\mathbf{L}^{\mathrm{fk}}_{b,t,k}(\hat{\mathbf{x}}_0)-\mathbf{L}^{\mathrm{gt}}_{b,t,k}\rVert_2^2}
    {\sum_{b,t}\nu_{b,t}},
    \qquad
    \omega_{b,t,k}=\operatorname{softmax}_k(-d^{\mathrm{gt}}_{b,t,k}/\tau),
\end{equation}
with $\tau=0.03$ and unit loss weight. The main-text expression omits $K$, batch averaging, and validity
masking. Ground-truth fields, points, and weights are detached; gradients through kinematics and the
object-frame transform reach only root translation, link rotations, and object pose, not the field
branch. For w/o IF, Eq.~\ref{eq:generator_stable_field} rebuilds ground-truth fields within $10^{-6}$\,m
of stored values, preserving the objective.

\subsection{Spatial Conditioning}
\label{sec:app-generator_conditioning}

\paragraph{Conditioning patterns.}
A per-element binary mask $\mathbf{m}$ selects normalized clean values $\mathbf{c}$. Commands affect only the nine object-pose channels, not object velocity, and exclude padding. Each training example independently samples a pattern from Table~\ref{tab:generator_conditioning}.

\begin{table}[!htbp]
    \centering
    \small
    \caption{Spatial conditioning patterns during training. All modes additionally condition frame $0$ of every feature channel. $N$ denotes valid sequence length.}
    \label{tab:generator_conditioning}
    \begin{tabular}{l>{\raggedright\arraybackslash}p{0.56\linewidth}r}
        \toprule
        Mode & Additional object-pose conditions & Share \\
        \midrule
        Default & None & $30\%$ \\
        Full trajectory & All valid frames & $30\%$ \\
        Target & Final frame $N-1$ & $30\%$ \\
        Waypoints & $n\sim\mathcal{U}\{1,\ldots,5\}$ frames sampled uniformly without replacement & $10\%$ \\
        \bottomrule
    \end{tabular}
\end{table}
\vspace{-1em}

\paragraph{Standing-pose prefix.}
With probability $0.3$, a 20-frame transition is prepended after cropping and before normalization.
It starts from the tracker's default joints, zero velocity, and a grounded root height, and uses a
quintic Hermite curve with terminal velocity at $10\%$ of the clip's initial velocity. Object pose is
fixed, and the standing-state field is recomputed. The augmented sequence is capped at 300 frames
and conditioned on its new first frame. Evaluation uses recorded initial states.
\vspace{-1em}

\paragraph{Mask embedding.}
Separate bias-free projections embed $\mathbf{m}$ to width $512$ for each stream and injection point, before the first encoder and after cross-stream exchange.
\vspace{-1em}

\paragraph{Clean overwrite at sampling.}
Clean conditions are restored before network evaluation and after each DDIM update
(Section~\ref{sec:colm_generator}), including guided target/waypoint sampling below; conditioned values receive no noise.

\subsection{Endpoint Guidance}
\label{sec:app-generator_guidance}
Target and waypoint modes use guidance on the de-normalized clean prediction to smooth endpoint
approach and limit object acceleration. For valid length $N_b$, the last 30 frames
$\mathcal{F}_b=\{N_b-30,\ldots,N_b-1\}$ share the commanded endpoint $(\bar p_b,\bar R_b)$.
Let $p_{b,f},R_{b,f}$ be predicted object poses. The energy is
\begin{equation}
    \begin{aligned}
        E_{\mathrm{ep}}&=\operatorname{mean}_{b,\,f\in\mathcal{F}_b}
            \lVert p_{b,f}-\bar p_b\rVert_2^2,\\
        E_{\mathrm{rot}}&=\operatorname{mean}_{b,\,f\in\mathcal{F}_b}
            \lVert R_{b,f}-\bar R_b\rVert_F^2,\\
        E_{\mathrm{acc}}&=\operatorname{mean}_b\sum_{i=0}^{N_b-3}
            [\lVert a_{b,i}\rVert_2-a_{\max}]_+^2,\\
        a_{b,i}&=p_{b,i+2}-2p_{b,i+1}+p_{b,i},\\
        \mathcal{E}&=E_{\mathrm{ep}}+0.045E_{\mathrm{rot}}+8E_{\mathrm{acc}},
    \end{aligned}
    \label{eq:generator_guidance_energy}
\end{equation}
where $[u]_+=\max(u,0)$. The rotation coefficient is $r^2/2$ for $r=0.3$\,m.
The threshold $a_{\max}=0.0085$\,m/frame$^2$ approximates the large-box ground-truth 99th percentile
($8.48$\,mm/frame$^2$), avoiding penalties on genuine pick-up and put-down acceleration.
Constants are shared across objects, padding is excluded, and all experiments use only this object-pose energy.

Guidance is inactive for the first 4 of 50 DDIM steps; each remaining step applies ten updates to
$z=\hat{\mathbf{x}}_0$, differentiating through de-normalization:
\begin{equation}
    \begin{aligned}
        \tilde g_b&=\operatorname{Blur}_{\sigma=2}
            (\nabla_{z_b}\mathcal{E})\odot\mathbb{1}_C,\\
        \rho_b&=\sqrt{\frac{\sum_{f=0}^{N_b-1}\sum_{d\in C}\tilde g_{b,f,d}^{\,2}}
            {N_b|C|}},\qquad
        z_b\leftarrow z_b-0.0015\,\frac{\tilde g_b}{\rho_b}.
    \end{aligned}
    \label{eq:generator_guidance_update}
\end{equation}
Gaussian smoothing uses two-frame standard deviation and replicate padding at valid clip boundaries.
$C$ includes root translation, link rotations, and object pose. Body gradients are zero for this energy,
but remain in the per-clip RMS normalization over $C$ and valid frames. The denominator is clamped
below at $10^{-12}$. Clean conditions are restored after the DDIM update.

\subsection{Hyperparameters}
\label{sec:app-generator_hyperparameters}
Table~\ref{tab:generator_hyperparameters} lists the hyperparameters of CoLM-Generator; the noise schedule and timestep sampling follow~\citet{iddpm}.

\begin{table}[!t]
    \centering
    \small
    \caption{CoLM-Generator hyperparameters. Loss weights and guidance constants are given with their equations in Appendices~\ref{sec:app-generator_training} and~\ref{sec:app-generator_guidance}.}
    \label{tab:generator_hyperparameters}
    \begin{tabular}{ll}
        \toprule
        Hyperparameter & Value \\
        \midrule
        \multicolumn{2}{l}{\textit{Architecture}} \\
        Transformer width & $512$ \\
        Encoder layers per stream & $4$ before and $4$ after the exchange \\
        Exchange decoder layers per stream & $2$ \\
        Attention heads & $4$ \\
        Feed-forward width & $1024$ \\
        Dropout & $0.1$ \\
        Activation & GELU \\
        Text encoder & CLIP ViT-B/32, frozen \\
        Geometry encoder & $\mathrm{Linear}(3072,512)$, ReLU, $\mathrm{Linear}(512,512)$ \\
        Trainable parameters & $73.05$M \\
        \midrule
        \multicolumn{2}{l}{\textit{Training}} \\
        Diffusion steps & $1000$ \\
        Noise schedule & Cosine \\
        Prediction target & Clean sequence $\mathbf{x}_0$ \\
        Timestep sampling & Importance sampling by loss second moment \\
        Condition dropout & $0.1$ for text and geometry, independently \\
        Optimizer & AdamW \\
        Learning rate & $2\times10^{-4}$, constant after $1000$ warm-up steps \\
        Weight decay & $0.01$ \\
        Batch size & $192$ per GPU, $768$ in total \\
        Gradient-norm clipping & $1.0$ \\
        EMA decay & $0.999$ \\
        Precision & bfloat16 mixed precision \\
        Training steps & $30{,}000$ \\
        Checkpoint & EMA weights at the final step \\
        Hardware & $4$ NVIDIA RTX 6000 Ada Generation GPUs \\
        Training time & About $6$ hours \\
        \midrule
        \multicolumn{2}{l}{\textit{Sampling}} \\
        Sampler & DDIM, $\eta=0$ \\
        Sampling steps & $50$, respaced from $1000$ \\
        Classifier-free guidance scale & $1.0$ (conditional prediction only) \\
        \bottomrule
    \end{tabular}
\end{table}

\section{CoLM-Tracker Details}
\label{sec:app-tracker_detail}
One HDMI-based~\citep{hdmi} policy is trained per reference clip in MuJoCo Warp~\citep{mujoco}
through mjlab~\citep{mjlab}. Settings are shared; only the reference, object asset, and contacting
hands vary by clip.

\subsection{Observations, Actions, and Policy Architecture}
\label{sec:app-tracker_policy}

\paragraph{Observations.}
At 50\,Hz, reference commands provide robot-frame keypoint and joint positions at 1, 2, 8, 16, and
32 steps ahead, plus motion phase. Proprioception includes root angular velocity, projected gravity,
joint positions at the current and 1, 2, 3, 4, and 8 previous steps, and the last three actions;
Gaussian noise standard deviations for the first three terms are 0.05, 0.05, and 0.015.
Object position and orientation in the root frame receive 2\,cm and 0.05\,rad noise once at episode
start and remain fixed, so the actor receives no live object-pose feedback.

The critic additionally receives noise-free nine-step proprioceptive histories; future root pose;
future-reference/current-body pose and velocity differences; root linear velocity; ankle positions
and velocities; ankle, pelvis, and torso heights; applied actions and joint torques; live noise-free
object pose; and future-reference/current-object pose differences.
\vspace{-1em}

\paragraph{Actions.}
The actor predicts offsets from the default configuration of 29 body joints, scaled per joint from
0.07\,rad (wrist pitch/yaw) to 0.55\,rad (hip pitch/yaw and waist yaw), tracked by joint-level PD.
Grasping uses Dex3 hands with binary open/close commands; other tasks use rubber hands.
Training samples actuation delay from 2--6 physics steps (10--30\,ms) and first-order action-filter
coefficient from $[0.8,1.0]$ per episode.
\vspace{-1em}

\paragraph{Policy architecture.}
The actor MLP has hidden widths $(512,256,256)$ and outputs diagonal-Gaussian actions from reference,
proprioceptive, and fixed object observations. The critic uses widths $(512,256,128)$ and a scalar
value head with the additional privileged inputs. Layer normalization precedes Mish activations.
The actor is evaluated and deployed directly, without distillation.

\subsection{Rewards}
\label{sec:app-tracker_rewards}

\paragraph{Tracking rewards.}
Table~\ref{tab:tracker_rewards} lists weights and scales. Tracking terms use $\exp(-\bar e/\sigma)$,
with mean errors over the corresponding bodies/joints. Keypoints are root-relative and root terms
are world-frame. Upper-body terms use shoulder, elbow, and wrist links; lower-body terms use hip, knee, and ankle links;
joint terms cover waist, hip, knee, shoulder, and elbow. Summed rewards are not clipped.

\begin{table}[!htbp]
    \centering
    \small
    \caption{Reward terms of CoLM-Tracker. The interaction reward is removed in the w/o $r_t^{\mathrm{IF}}$ ablation.}
    \label{tab:tracker_rewards}
    \begin{tabular}{llrr}
        \toprule
        Group & Term & Weight & $\sigma$ \\
        \midrule
        Body tracking & Upper-body keypoint position (local) & $0.5$ & $0.3$ \\
                      & Upper-body keypoint orientation (local) & $0.5$ & $0.4$ \\
                      & Lower-body keypoint position (local) & $0.5$ & $0.3$ \\
                      & Lower-body keypoint orientation (local) & $0.5$ & $0.4$ \\
                      & Root position & $0.5$ & $0.5$ \\
                      & Root orientation & $0.5$ & $0.5$ \\
                      & Body linear velocity & $0.5$ & $0.5$ \\
                      & Body angular velocity & $0.5$ & $2.5$ \\
                      & Joint position & $0.5$ & $0.25$ \\
                      & Joint velocity & $0.5$ & $2.5$ \\
        \midrule
        Object tracking & Object position & $2.5$ & $0.2$ \\
                        & Object orientation & $1.5$ & $0.3$ \\
        \midrule
        Interaction & Interaction field $r_t^{\mathrm{IF}}$ & $2.0$ & $0.1$ \\
        \midrule
        Regularization & Action rate & $0.1$ & -- \\
                       & Joint velocity & $5\times10^{-4}$ & -- \\
                       & Joint position limit & $10$ & -- \\
                       & Joint torque limit & $0.01$ & -- \\
                       & Survival & $1.0$ & -- \\
        \midrule
        Feet & Impact force & $1.0$ & -- \\
             & Foot slip & $0.5$ & -- \\
             & Air time (threshold $0.5$\,s) & $5.0$ & -- \\
             & Survival & $1.0$ & -- \\
        \bottomrule
    \end{tabular}
\end{table}
\vspace{-1em}

\paragraph{Interaction reward.}
$r_t^{\mathrm{IF}}$ uses the $K=15$ body keypoints and $M=24$ object anchors of Appendix~\ref{sec:app-generator_representation}, stacked in the object frame as $\mathbf{V}^{\mathrm{cur}}_t$ for the simulated state and $\mathbf{V}^{\mathrm{ref}}_t$ for the reference. A single operator $\mathbf{W}^{\mathrm{ref}}_t$ is built from the reference geometry with the weights of Eq.~\ref{eq:generator_stable_field} and applied to both:
\begin{equation}
\mathbf{L}^{\mathrm{cur}}_t=(\mathbf{I}-\mathbf{W}^{\mathrm{ref}}_t)\,\mathbf{V}^{\mathrm{cur}}_t,
\qquad
\mathbf{L}^{\mathrm{ref}}_t=(\mathbf{I}-\mathbf{W}^{\mathrm{ref}}_t)\,\mathbf{V}^{\mathrm{ref}}_t .
\label{eq:tracker_if_reward}
\end{equation}
Using reference weights for both fields isolates body-point displacement; anchors share fixed
rest-frame positions. The reward is $r_t^{\mathrm{IF}}=\exp(-e_t/\sigma)$, with
$e_t=\sum_{k=1}^{K}\alpha_k\|\mathbf{L}^{\mathrm{cur}}_{t,k}-\mathbf{L}^{\mathrm{ref}}_{t,k}\|_2$ and
$\alpha_k=\operatorname{softmax}_k(-d_k^{\mathrm{ref}}/\tau)$, $\tau=0.1$.
Here $d_k^{\mathrm{ref}}$ is the nearest-anchor distance; anchor rows have zero reward weight.

\subsection{Training, Simulation, and Domain Randomization}
\label{sec:app-tracker_training}

\paragraph{Simulation and termination.}
Physics runs at $200$\,Hz. Object collision geometry is obtained by convex decomposition of the object mesh with CoACD~\citep{coacd}, and the object mass is randomized over $0.5$--$1.5$\,kg. An episode lasts at most the length of its reference clip. It terminates when an error remains above its threshold for $25$ consecutive control steps ($0.5$\,s): a maximum keypoint position error of $0.5$\,m or orientation error of $1.2$\,rad, measured for the torso in the world frame and for all keypoints relative to the root, an object position error of $0.3$\,m, or an object orientation error of $0.5$\,rad. Episodes whose physics state diverges are also terminated.
\vspace{-1em}

\paragraph{Initialization and curriculum.}
Reference states receive perturbations up to 5\,cm horizontally and 1\,cm vertically in root and object
position; 0.1\,rad roll/pitch and 0.2\,rad yaw; 0.2\,m/s and 0.5\,rad/s root velocity; and 0.1 joint
position/velocity noise. Reverse curriculum starts in the last 64-frame bin, moving back one bin when
EMA survival (decay 0.98) reaches 0.6 or after 4000 resets without progress. A 0.2 fraction of episodes
starts anywhere in the clip.
\vspace{-1em}

\paragraph{Domain randomization.}
Robot link masses are scaled by factors in $[0.9,1.1]$. Foot and wrist contacts use static friction in $[0.3,1.6]$, dynamic friction in $[0.3,1.2]$, and restitution in $[0,0.2]$. The pelvis and torso centers of mass are shifted by up to $2$\,cm, joint offsets are perturbed by up to $0.01$\,rad, and object friction is drawn from $[0.3,1.0]$. Actuation delay, action filtering, and observation noise are randomized as described in Appendix~\ref{sec:app-tracker_policy}.
\vspace{-1em}

\paragraph{Optimization.}
Table~\ref{tab:tracker_ppo} lists the training hyperparameters of PPO~\citep{ppo}. Observations are normalized with running statistics.

\begin{table}[!htbp]
    \centering
    \small
    \caption{Training hyperparameters of CoLM-Tracker, shared by all reference clips.}
    \label{tab:tracker_ppo}
    \begin{tabular}{ll}
        \toprule
        Hyperparameter & Value \\
        \midrule
        Parallel environments & $4096$ \\
        Environment steps & $3\times10^{8}$ \\
        Rollout length & $32$ \\
        Epochs per iteration & $5$ \\
        Minibatches per epoch & $8$ \\
        Clip ratio & $0.2$ \\
        Discount $\gamma$ & $0.99$ \\
        GAE $\lambda$ & $0.95$ \\
        Learning rate & $10^{-4}$, adapted to a KL target of $0.01$ \\
        Entropy coefficient & $0.001$ \\
        Gradient-norm clipping & $1.0$ \\
        Initial action standard deviation & $1.5$ \\
        Value-target normalization & Running statistics \\
        Hardware & $1$ NVIDIA RTX A6000 GPU per reference clip \\
        \bottomrule
    \end{tabular}
\end{table}

\section{Real-World Deployment}
\label{sec:app-deployment}

\paragraph{System and observations.}
We deploy on a 29-DoF Unitree G1 with Dex3-1 hands for \emph{Carry Tripod} and rubber hands otherwise.
The HDMI stack~\citep{hdmi} exchanges state/commands at $200$\,Hz, runs the ONNX policy at $50$\,Hz,
and uses joint-level PD. A single FoundationPose~\citep{foundationpose} estimate is transformed into
the robot frame using the world-frame pelvis pose at handover, then held as in training
(Appendix~\ref{sec:app-tracker_policy}). There is no online root-pose estimator or odometry.
Feedback comprises IMU orientation/angular velocity, joint encoders, and previous actions;
the reference advances by clock, with no subsequent object-pose feedback.

\begin{figure}[!ht]
    \centering
    \includegraphics[width=\textwidth]{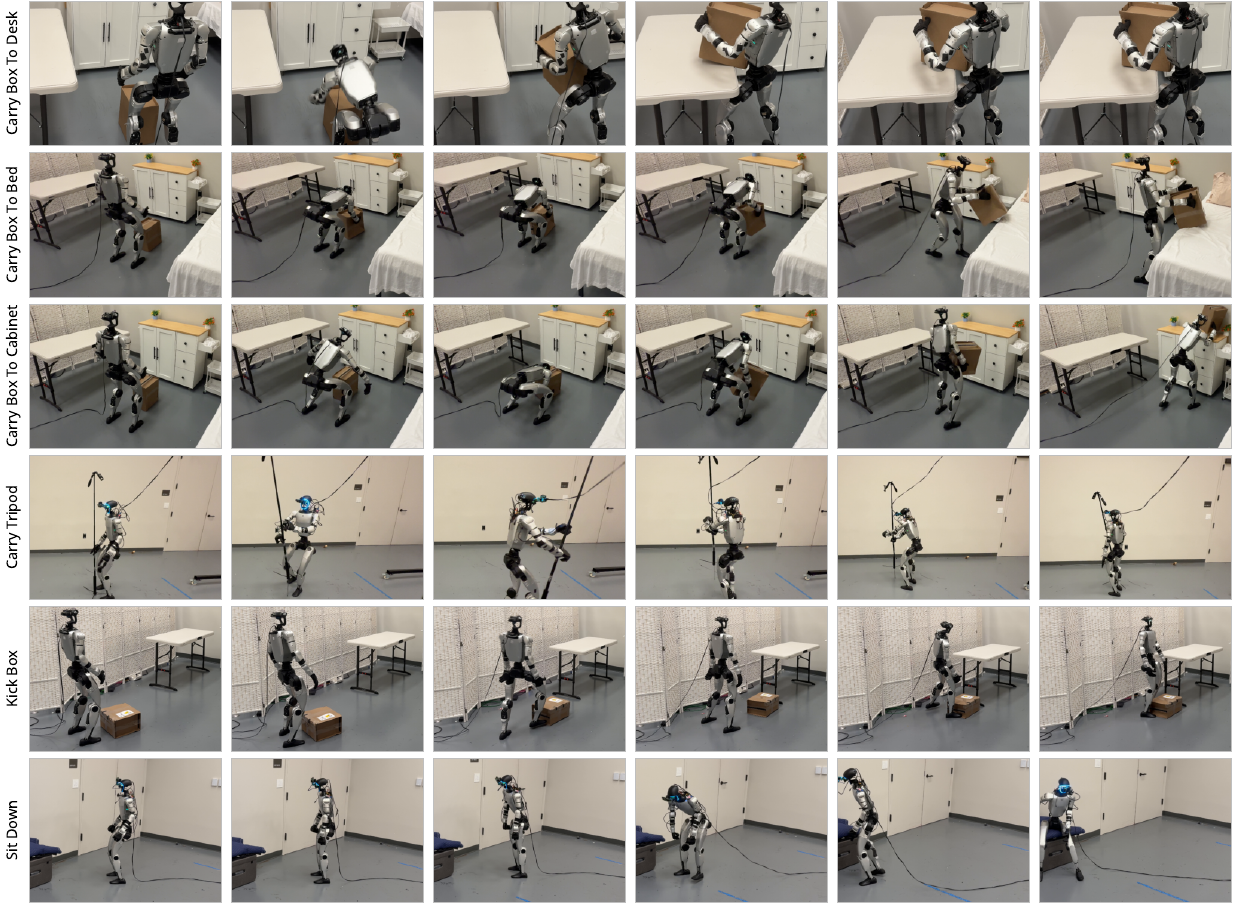}
    \caption{\textbf{Real-world deployment.} Key frames of each deployed task, in time order from left to
    right. Carrying the box is shown once per commanded target pose. Each panel follows the robot, so the
    viewpoint is fixed but the crop tracks it across the room.}
    \label{fig:realworld_strip}
\end{figure}

\paragraph{Objects and tasks.}
All physical objects are measured and reconstructed as meshes and are absent from the motion dataset.
The carton measures $20\times29\times35$\,cm and stands upright for carrying; for kicking, it rests on
its $29\times35$\,cm face. The tripod is $1.75$\,m tall. The seat is a
$0.51\times0.645\times0.38$\,m storage tote with a blanket raising its surface to $0.465$\,m,
close to the generated chair's $0.46$\,m seat. It replaces the chair because the latter slid when loaded.

All tasks use the same generator checkpoint and begin from standing through the prefix described in
Appendix~\ref{sec:app-generator_conditioning}. The three carton-carry settings share a start pose
$0.5$\,m ahead and the prompt ``Lift the largebox, move the largebox, and put down the largebox.''
Only the commanded endpoint differs (Table~\ref{tab:realworld_targets}); duration follows the shared
rule $3.3+1.2d$ seconds for carry distance $d$ in metres. Target height is the surface height plus the
carton's $17.5$\,cm half-height, and target yaw is the approach azimuth.
The other tasks use text and the first frame without an object-pose command.
For \emph{Carry Tripod}, ``Lift the tripod, move the tripod, and put down the tripod.'' produces an
$8.0$\,s sequence with a two-handed $18$\,cm lift and a model-selected placement $1.21$\,m away.
For \emph{Kick Box}, ``Kick the smallbox, and set it back down.'' uses the flattened carton $0.45$\,m
ahead over $5.6$\,s. \emph{Sit Down} approaches a seat $1.2$\,m ahead and turns $135^\circ$ over $5.5$\,s.

\begin{table}[!ht]
    \centering
    \small
    \caption{Commanded object endpoints of the three carrying settings, in the robot's start frame. The
    start pose is identical in all three.}
    \label{tab:realworld_targets}
    \begin{tabular}{lrrrr}
        \toprule
        Destination & Commanded position (m) & Yaw & Carry distance & Clip length \\
        \midrule
        Desk & $(1.50,\ 0.00,\ 0.955)$ & $0^\circ$ & $1.00$\,m & $4.5$\,s \\
        Bed & $(0.00,\ 1.60,\ 0.815)$ & $+90^\circ$ & $1.68$\,m & $5.6$\,s \\
        Cabinet & $(0.00,\ -1.72,\ 1.075)$ & $-90^\circ$ & $1.79$\,m & $5.8$\,s \\
        \bottomrule
    \end{tabular}
\end{table}

\paragraph{Reference selection and tracking.}
We draw multiple samples per task under a fixed seed with Table~\ref{tab:generator_hyperparameters}'s
DDIM settings and $30$-frame endpoint guidance for carton carrying
(Appendix~\ref{sec:app-generator_guidance}). An automatic MuJoCo-geometry score rewards endpoint
accuracy, two-handed holding, and flat placement on the target surface, while penalizing floor/furniture penetration and
contact-free object motion. Each selected reference gets a separate tracker trained as in
Appendix~\ref{sec:app-tracker_detail}.

\paragraph{Evaluation.}
Each of six settings has $20$ trials. Success requires completion and final object position within
$20$\,cm of the reference endpoint; simulation instead thresholds mean rollout error
(Appendix~\ref{sec:app-eval_setup}). Figure~\ref{fig:realworld_deployment} reports $111/120$
successes; carrying outcomes and confounds are discussed in Appendix~\ref{sec:app-failure_tracking}.

\section{Evaluation Protocols}
\label{sec:app-evaluation}

\subsection{Common Setup}
\label{sec:app-eval_setup}

\paragraph{Contact F1.}
Generation compares decoded and ground-truth motions in one MuJoCo scene. Contact occurs when a
keypoint link's convex geometry is within 2\,cm of the object's (\texttt{mj\_geomDistance}), using
the 15 keypoints of Appendix~\ref{sec:app-generator_representation}. F1 is computed over common frames per clip,
then averaged; clips with neither predicted nor reference contact score 1. Retargeting compares
source human-mesh labels (Appendix~\ref{sec:app-retarget}) with the same 2\,cm criterion on
rubber-hand/ankle links, also averaging per-clip F1.
\vspace{-1em}

\paragraph{Gap, Jitter, and Foot Skate.}
Gap averages robot-link/object-surface distances over missed reference contacts, then over clips
with at least one miss. Distances are capped at 15\,cm because larger convex-mesh queries are unreliable.
Jitter is mean global-link third-derivative magnitude at 30\,fps, in $10^2$\,m/s$^3$; comparisons require
the same frame rate and skeleton. Foot Skate averages ankle/toe speed in cm/s over frames marked by
the representation's foot-contact channels (Table~\ref{tab:generator_features}).
\vspace{-1em}

\paragraph{Joint Limit.}
Joint Limit is the fraction of decoded G1 joint angles outside URDF limits, following the decoding
protocol of Appendix~\ref{sec:app-generator_representation}.
\vspace{-1em}

\paragraph{Object pose errors.}
Translation uses Euclidean distance (cm), orientation geodesic angle (degrees). Superscript ``end''
denotes final-frame error; otherwise errors average over frames. Human-generation baselines are
measured after retargeting. Tracking compares the rollout-end object pose (including terminated
rollouts) with the reference endpoint, averaging over environments.
\vspace{-1em}

\paragraph{Semantic metrics.}
FID~\citep{fid}, R@3, MM-Dist, and Diversity~\citep{humanml3d} use a TMR-style evaluator~\citep{tmr}
trained only on the training split. ACTOR-style encoders use four layers, four heads, width 256,
feed-forward width 1024, and frozen DistilBERT~\citep{distilbert} text features. Training uses
800 epochs, batch size 32, learning rate $10^{-4}$, and 40--300-frame clips. TMR contrastive,
reconstruction, KL, and latent loss weights are $(0.1,1,10^{-5},10^{-5})$, with temperature 0.1;
caption similarity above 0.85 excludes a negative pair.
Motion inputs concatenate 369 body channels, 18 object channels, and a per-frame 128-point object BPS,
excluding interaction fields for all ablations. FID uses embeddings against ground-truth clips cut
to matching lengths. R@3 retrieves within 32-clip pools; MM-Dist compares each motion with its own
caption; Diversity follows InterAct's embedding-based implementation.
\vspace{-1em}

\paragraph{Tracking success.}
Success requires completion without termination and mean object-position error at most 20\,cm.
Each policy runs one episode per environment (1024 total), starting at frame 0 after 64 warm-up steps.
Generation-table SR uses the same 100-clip benchmark, criterion, and per-reference training
(Appendix~\ref{sec:app-tracker_detail}); CoLM-Generator reuses the policies of
Section~\ref{sec:exp-tracker}, giving identical averages.

\subsection{Retargeting}
\label{sec:app-eval_retarget}
GMR retains the recorded object trajectory; OmniRetarget uses holosoma's interaction-mesh optimization
with default constraints. All methods share the 9,130 of 10,412 clips for which OmniRetarget returns a
feasible solution; GMR and our refinement return solutions for all clips. Retargeting F1 excludes clips
with no source or robot contact.

\subsection{Text-Conditioned Generation}
\label{sec:app-eval_generation}

\paragraph{Test clips.}
Each method generates one motion per eligible test clip (597 clips of at least 40 frames), using its
description, object, first frame, and recorded length capped at 300 frames (79 clips reach the cap).
All methods are scored in the 504-dimensional G1 space against the same ground truth.
Our sampler settings are in Table~\ref{tab:generator_hyperparameters}.
\vspace{-1em}

\paragraph{Baselines.}
DreamControl and Kimodo generate body motion paired with ground-truth object trajectories.
DreamControl uses the first sample per clip, resampled from 20 to 30\,fps; its 196-frame output cap
truncates predictions and ground truth equally. Kimodo receives per-frame ground-truth positions
and orientations of contacting end effectors selected from the clip geometry, plus root path,
height, and facing direction.
CHOIS + Retarget generates human and object motion and uses our dataset retargeting pipeline.
CHOIS (G1) replaces only the skeleton with CoLM's body/object features
(Table~\ref{tab:generator_features}), retaining the released architecture and settings and our training
clips/split. Ours (Human) + Retarget uses our architecture, training clips/split, text encoder, and
sampling schedule with 22 SMPL-H joints; samples share our clip order and noise and use the same
retargeting pipeline.

\subsection{Spatial Control}
\label{sec:app-eval_control}
Commands are ground-truth object poses at the final frame (target), valid zero-based frames 29, 59,
and 89 plus the final frame (waypoints), or every frame (full trajectory). Both CHOIS variants use the
same waypoint indices as ours and are evaluated only in waypoint mode; CHOIS receives them through
its input. Ours (Human) + Retarget overwrites conditions in human space and is measured after retargeting.

For Figure~\ref{fig:generator_control}, each box is generated separately from a test-set first frame
and a target grid cell. A planner places its start 0.6--1.0\,m from the goal, oriented for forward
carrying; generated segments are transformed into one shared world frame.

\subsection{Tracking}
\label{sec:app-eval_tracking}
The benchmark selects 20 clips per category from 60--300-frame test clips. Descriptions must contain
verbs from only one category: carry (lift, pick, carry, raise), push, pull (pull, drag), kick, or sit.
Reference geometry must also match. Carry/push/pull require hand contact and at least 0.3\,m horizontal
object displacement, with lifting for carry and ground motion for push/pull; kick requires foot but
no hand contact, and sit requires pelvis contact. Contact must hold for at least 20\% of frames by
Appendix~\ref{sec:app-retarget}; lifting requires the object's lowest point to rise more than 5\,cm
above its clip minimum for at least 20\% of frames.

Sampling cycles through objects in a fixed-seed random order to maximize coverage. The 100 clips span
48 objects from all six sources, with two-hand, one-hand, one-foot, and pelvis contacts in 33, 27, 20,
and 20 clips. CoLM-Generator produces the references, and every tracker trains one policy per
reference. Table~\ref{tab:tracking_benchmark} summarizes the set.

\begin{table}[!htbp]
    \centering
    \small
    \caption{\textbf{Tracking benchmark summary.} Objects are counted by source-specific instance; an object may occur in multiple categories.}
    \label{tab:tracking_benchmark}
    \begin{tabular}{lrrrr}
        \toprule
        Category & Clips & Sources & Objects & Frames \\
        \midrule
        Carry & 20 & 5 & 20 & $68$--$300$ \\
        Push & 20 & 2 & 8 & $95$--$262$ \\
        Pull & 20 & 3 & 15 & $127$--$289$ \\
        Kick & 20 & 2 & 11 & $127$--$275$ \\
        Sit & 20 & 5 & 20 & $153$--$299$ \\
        \bottomrule
    \end{tabular}
\end{table}

\section{Failure Mode Analysis}
\label{sec:app-failure}
We use the main experiments' clips and metrics to examine failures at each stage.

\subsection{Retargeting}
\label{sec:app-failure_retarget}
On the 9,130 shared clips (Appendix~\ref{sec:app-eval_retarget}), Contact F1 has median 0.91 and mean
0.83; 754 clips (8.3\%) score below 0.5. Reference contact density, the fraction of contacting
frame-region pairs, has median 0.078 in these failures versus 0.310 otherwise. F1 increases with
density (correlation 0.49).

\vspace{-1em}

\paragraph{Why sparse contact is hard.}
Brief contacts provide weak refinement constraints relative to smoothness and reference penalties.
F1 is also sensitive to false positives when true contacts are few; a handful of robot-only contacts
within 2\,cm can halve precision.
\vspace{-1em}

\paragraph{Where it concentrates.}
CHAIRS has mean F1 0.57 and 32.1\% of clips below 0.5, compared with 3.8\% (OMOMO), 6.3\% (IMHD),
8.3\% (BEHAVE), 8.5\% (InterCap), and 11.4\% (NeuralDome). Its failing clips have median density 0.050.
Sitting primarily loads the pelvis, which affects object alignment but not joint refinement
(Appendix~\ref{sec:app-retarget_refinement}); F1 scores the hands and feet, whose contacts are sparse.
CHAIRS also has more foot contact (10.2\% left, 10.9\% right, versus 2--3\% elsewhere), and nearby chair
geometry can yield robot-only contacts within the threshold.

\subsection{Generation}
\label{sec:app-failure_generation}
Outside training object/motion coverage (Appendix~\ref{sec:app-dataset_sources}), smooth,
text-consistent motions can have hands closing off-surface or objects moving without being held.
Body/object tracking cannot reliably recover these missing interactions.

\subsection{Tracking}
\label{sec:app-failure_tracking}
The actor lacks live object-pose feedback (Appendix~\ref{sec:app-tracker_policy}), though object motion
may affect proprioception. Desk and tripod carrying achieve 100\% success
over 1.00 and 1.21\,m; bed and cabinet each fail twice in 20 trials (90\%) over 1.68 and 1.79\,m
with turns (Appendix~\ref{sec:app-deployment}), confounding distance, turning, and feedback effects.

\section{Additional Experiments}
\label{sec:app-additional-experiments}

\subsection{Cross-Dataset Evaluation on HiPHI}
\label{sec:app-hiphi}
\begin{figure}[p]
    \centering
    \includegraphics[width=\textwidth]{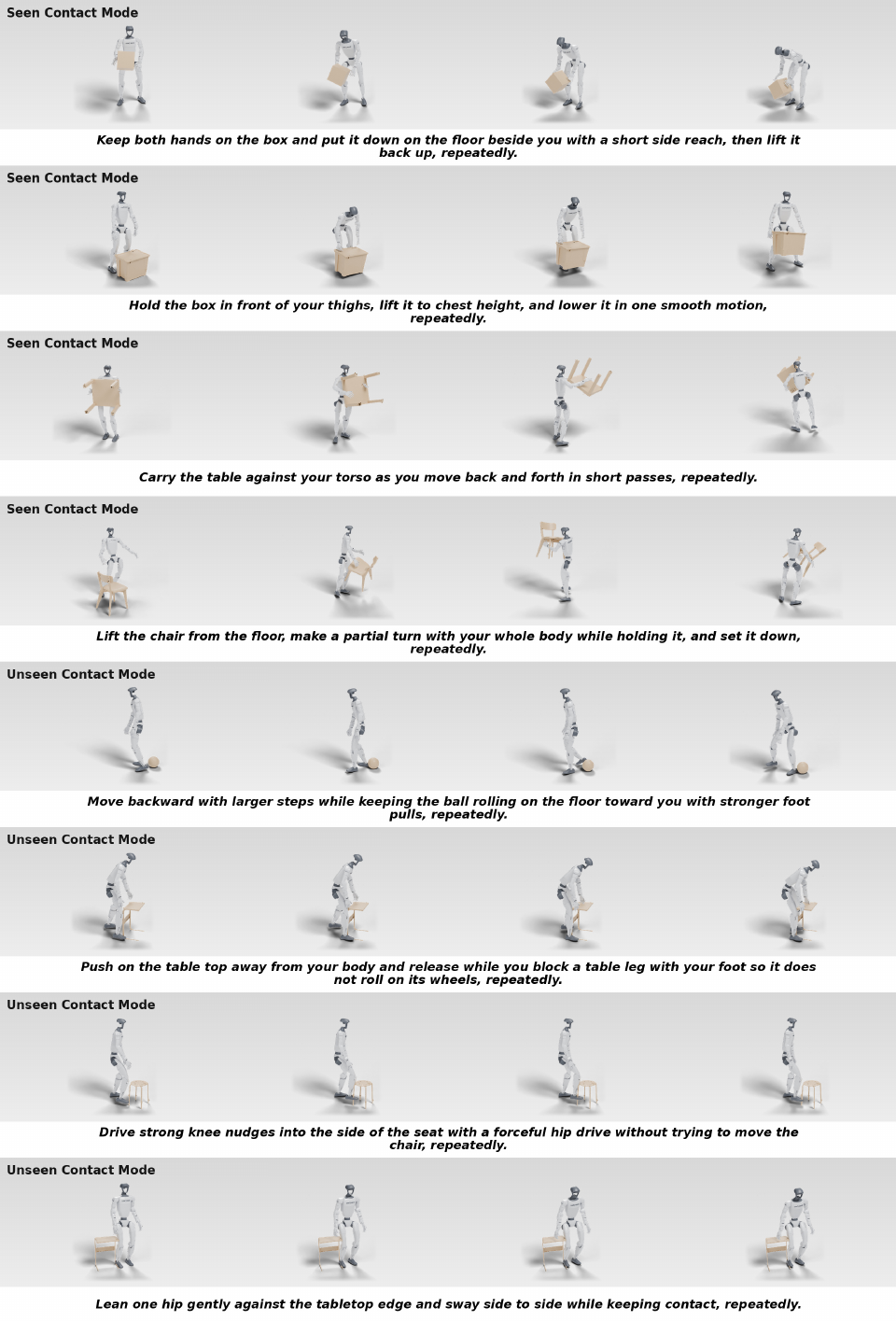}
    \caption{\textbf{Motion generation on HiPHI.} Each row shows four selected frames from one generated kinematic reference in temporal order, with the original HiPHI text annotation below.}
    \label{fig:app-hiphi-qualitative}
\end{figure}

On 20 HiPHI~\citep{hiphi} clips, the frozen generator uses original text, geometry, and initial
robot/object states without spatial commands. Table~\ref{tab:hiphi-evaluation} compares reference
joint-limit violations and simulation tracking success with the original single-seed benchmark, showing a remaining execution gap;
Table~\ref{tab:hiphi-clips} lists the clips; Figure~\ref{fig:app-hiphi-qualitative} shows eight selected references.

\begin{table}[H]
    \centering
    \caption{\textbf{Quantitative evaluation on HiPHI and the original test set.}}
    \label{tab:hiphi-evaluation}
    \begin{tabular}{@{}l*{2}{c}@{}}
        \toprule
        Split & Joint Limit (\%) $\downarrow$ & Tracking SR (\%) $\uparrow$ \\
        \midrule
        Ours-test & 0.82 & 89.9 \\
        HiPHI     & 0.83 & 69.7 \\
        \bottomrule
    \end{tabular}
\end{table}

\begin{table}[H]
    \centering
    \caption{\textbf{Clips used in the HiPHI evaluation.} Interactions summarize the HiPHI annotations. Unseen indicates that we found no explicit match for the contact configuration in the available training captions.}
    \label{tab:hiphi-clips}
    \footnotesize
    \setlength{\tabcolsep}{4pt}
    \begin{tabular}{@{}llc@{}}
        \toprule
        HiPHI clip ID & Annotated interaction & Contact mode \\
        \midrule
        \verb|Placing-put_0005| & Lower the box with both hands & Seen \\
        \verb|Cause_motion-lift_0010| & Lift and lower the box & Seen \\
        \verb|Bringing-carry_0004| & Carry the table against the torso & Seen \\
        \verb|Cause_motion-lift_0009| & Lift, turn, and set down the chair & Seen \\
        \verb|Cause_motion-roll_0002| & Pull a rolling ball in with a foot & Unseen \\
        \verb|Cause_motion-push_0014| & Push the tabletop and brace it with a foot & Unseen \\
        \verb|Manipulation-nudge_0006| & Nudge a stationary stool with a knee & Unseen \\
        \verb|Manipulation-touch_0063| & Lean one hip against the table edge & Unseen \\
        \verb|Bringing-carry_0073| & Carry the box against the chest & Seen \\
        \verb|Bringing-carry_0332| & Carry the chair forward and level & Seen \\
        \verb|Bringing-carry_0081| & Carry the table sideways, one end raised & Seen \\
        \verb|Cause_motion-push_0045| & Push the box forward while walking & Seen \\
        \verb|Cause_motion-push_0012| & Push the table forward while walking & Seen \\
        \verb|Cause_motion-pull_0120| & Pull the chair while walking backward & Seen \\
        \verb|Cause_motion-pull_0016| & Lean back and pull the table & Seen \\
        \verb|Cause_motion-punt_0114| & Kick the ball straight ahead & Seen \\
        \verb|Cause_motion-punt_0009| & Slide the box with alternating kicks & Seen \\
        \verb|Change_posture-sit_down_0001| & Sit on the chair and stand again & Seen \\
        \verb|Posture-sit_0013| & Sit and hold the bench edges & Seen \\
        \verb|Cause_to_move_in_place-rotate_0164| & Turn the box about its vertical axis & Seen \\
        \bottomrule
    \end{tabular}
\end{table}

\subsection{Paired-Prompt Qualitative Examples}
\label{sec:app-paired-prompts}

\begin{figure}[p]
    \centering
    \includegraphics[width=\textwidth]{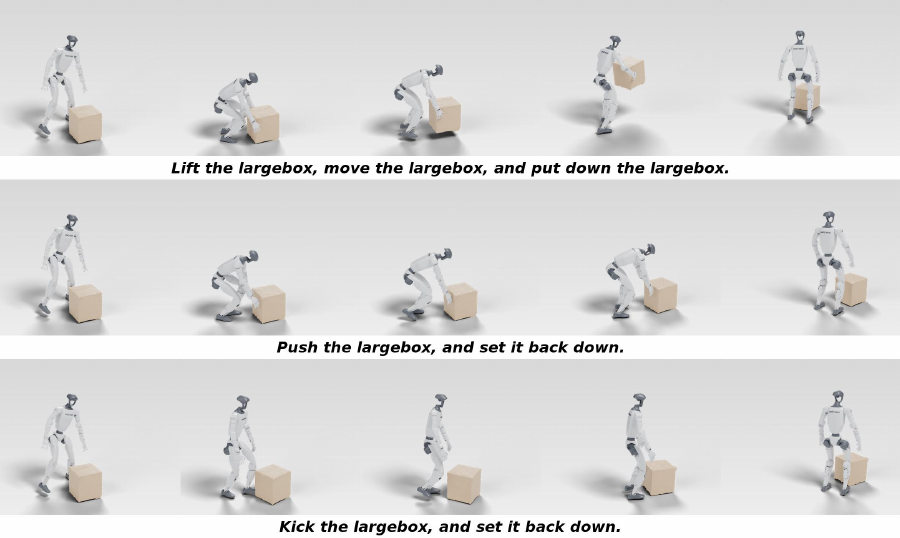}
    \caption{\textbf{Across actions.} The carry prompt lifts the box, while hand pushing and foot kicking move it near the ground.}
    \label{fig:app-paired-prompts}
\end{figure}

\begin{figure}[p]
    \centering
    \includegraphics[width=\textwidth]{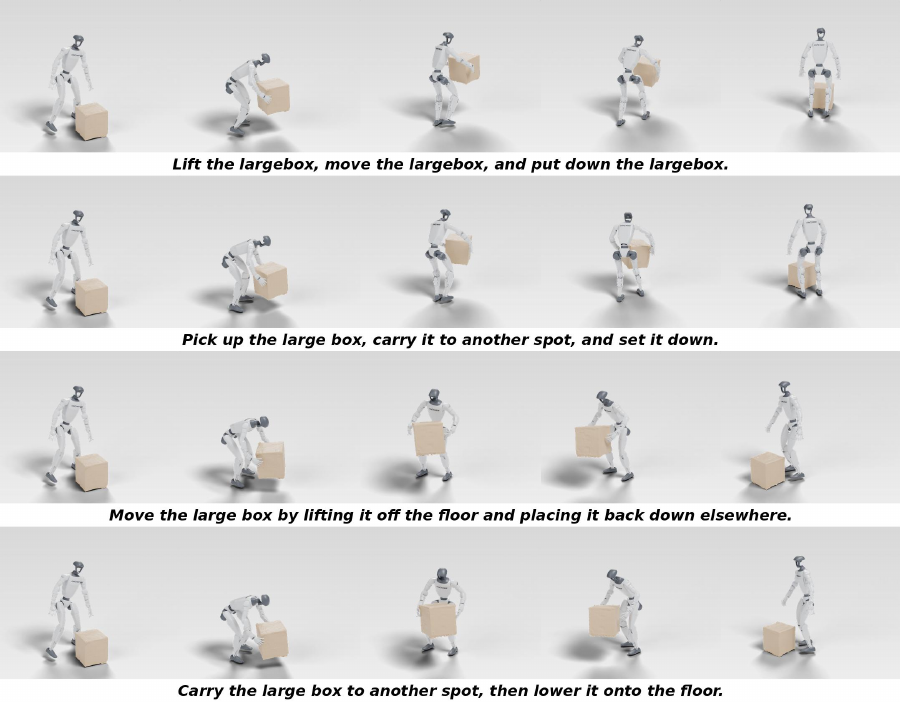}
    \caption{\textbf{Within carry.} All four carry phrasings produce lift, carry, and set-down sequences, with different carrying directions and final box placements in this selected example.}
    \label{fig:app-carry-paraphrases}
\end{figure}

Figures~\ref{fig:app-paired-prompts} and~\ref{fig:app-carry-paraphrases} vary prompts with box geometry,
robot/box initial states, length, and sampling noise fixed within each figure. These are selected
kinematic references, without tracking evaluation.

\end{document}